\documentclass[lettersize,journal]{IEEEtran}
\usepackage{amsmath,amsfonts}
\usepackage{algorithm}
\usepackage{array}
\usepackage[caption=false,font=normalsize,labelfont=sf,textfont=sf]{subfig}
\usepackage{booktabs}
\usepackage{multirow}
\usepackage{textcomp}
\usepackage{stfloats}
\usepackage{url}
\usepackage{verbatim}
\usepackage{xcolor}
\usepackage{graphicx}
\usepackage{overpic}
\usepackage{cite}
\usepackage{soul}
\usepackage{hyperref}
\usepackage[acronym]{glossaries}
\usepackage{cleveref}
\crefname{figure}{Fig.}{Figs.}
\Crefname{figure}{Fig.}{Figs.}
\crefname{subfigure}{Fig.}{Figs.}
\Crefname{subfigure}{Fig.}{Figs.}
\crefname{equation}{Eq.}{Eqs.}
\Crefname{equation}{Eq.}{Eqs.}

\usepackage{siunitx}
\DeclareSIUnit[number-unit-product = {}]\percent{\%}

\usepackage{pgfplots}    
\pgfplotsset{compat=1.17}   
\usepackage{tikz}
\usetikzlibrary{calc,arrows.meta}
\usepgfplotslibrary{groupplots}

\definecolor{barone}{RGB}{31,119,180}
\definecolor{bartwo}{RGB}{174,199,232}
\definecolor{barthree}{RGB}{255,127,14}
\definecolor{barfour}{RGB}{255,187,120}

\definecolor{pnpgreen}{RGB}{60,112,67}
\definecolor{senseblue}{RGB}{47,125,181}
\definecolor{actred}{RGB}{184,68,55}

\newacronym{oct}{OCT}{optical coherence tomography}
\newacronym{mpc}{MPC}{model predictive control}
\newacronym{rats}{RATS}{robot-assisted tissue surgery}
\newacronym{trats}{T-RATS}{thermal robot-assisted tissue surgery}
\newacronym{rmse}{RMSE}{root-mean-square error}
\newacronym{iou}{IoU}{intersection-over-union}
\newacronym{bbb}{BBB}{blood--brain barrier}

\AtBeginDocument{%
    \setlength{\abovedisplayskip}{4pt plus 1pt minus 1pt}%
    \setlength{\belowdisplayskip}{4pt plus 1pt minus 1pt}%
    \setlength{\abovedisplayshortskip}{0pt plus 1pt}%
    \setlength{\belowdisplayshortskip}{4pt plus 1pt minus 1pt}%
}

\newcommand{\projectwebsite}[1]{%
  \\[0.45em]\centerline{\normalsize\sf%
  \href{https://#1}{\underline{Project Website}}}}

\begin{document}
\bstctlcite{IEEEexample:BSTcontrol}

\title{T-RATS: MPC for Subsurface Robotic Laser Thermal Therapy}

\author{Vincent Y. Wang\textsuperscript{1*$^{\dagger}$},
Ravi Prakash\textsuperscript{1,2*$^{\dagger}$},
Arpit Mishra\textsuperscript{1,3},
Pei Zhong\textsuperscript{1},\\
Ryan P. McNabb\textsuperscript{1},
Loris Fichera\textsuperscript{4},
Patrick J. Codd\textsuperscript{1$\ddagger$}, 
L.J. Bridgeman\textsuperscript{1$\ddagger$}
\projectwebsite{raprakashvi.github.io/trats}
\thanks{$^{1}$Duke University, Durham, NC, USA.}%
\thanks{$^{2}$Johns Hopkins University, Baltimore, MD, USA.}%
\thanks{$^{3}$Indian Institute of Technology Kharagpur, West Bengal, India.}%
\thanks{$^{4}$Worcester Polytechnic Institute, Worcester, MA, USA.}%
\thanks{$^{*}$Equal contribution. $^{\ddagger}$Equal advising. $^{\dagger}$Corresponding authors: {\tt\small vincent.y.wang@duke.edu, ravi.prakash@jhu.edu}}%
\thanks{Code: \href{https://github.com/vyw2/t-rats-thermal-control}{\texttt{github.com/vyw2/t-rats-thermal-control}}}
\thanks{Project Page: \href{https://raprakashvi.github.io/trats}{\texttt{raprakashvi.github.io/trats}}}

}

\maketitle

\begin{abstract}
In oncology, thermal therapy improves drug delivery to tumors when a prescribed thermal dose is delivered throughout the target volume while limiting collateral damage to surrounding healthy tissue. 
Robotically controlled lasers can heat small, precisely placed spots across a large workspace, but heat keeps spreading after actuation and dose accumulates below the observable surface, so consistent volumetric dosing is hard to achieve by hand.
We present \acrfull{trats}, which combines a robotic laser platform, thermal sensing, and \acrfull{mpc} to deliver a cumulative thermal dose across a target tissue volume while enforcing spatially varying temperature limits. A finite-element heat-diffusion model predicts future temperatures, and a steady-state Kalman filter corrects the model's volumetric estimate with thermal images of the surface. Each control step takes \qty{131}{\ms} on a consumer GPU. 
Efficacy of the system was demonstrated in simulation, on a thermally responsive tissue phantom, and on \textit{ex vivo} porcine brain tissue. In phantom tissue, the predicted depth of thermal penetration matched coagulation boundaries in sectioned samples with a Dice score of 84.6\%, and filtering reduced the error at withheld surface nodes by up to 57\% relative to open-loop prediction. In \textit{ex vivo} porcine brain, \acrshort{trats} delivered 0.5 cumulative equivalent minutes at \qty{43}{\celsius} (CEM43) to 90.5--97.5\% of three target volumes, exceeding the temperature limits by a mean of at most \qty{0.74}{\celsius} over the violated region.
\end{abstract}


\section{Introduction}\label{sec:intro}
In oncology, controlled heating can enhance radiotherapy and chemotherapy through hyperthermia or destroy tissue directly through ablation~\cite{wust2002hyperthermia, vogel2003mechanisms}; either requires adequate heating throughout the target volume while limiting exposure of adjacent tissue. One such setting is the resection cavity after brain tumor surgery (e.g., glioblastoma or brain metastasis), where recurrences concentrate around the cavity~\cite{minniti2023feasibility} and the \acrfull{bbb} limits adjuvant drug delivery. Mild heating has transiently opened the \acrshort{bbb} in rats~\cite{bar2025thermal} and in patients after laser ablation~\cite{leuthardt2016hyperthermic}, so heating the cavity wall could improve drug delivery to residual tumor. Because a low thermal dose suffices~\cite{yarmolenko2011thresholds}, treatment can take minutes, which suits an intraoperative setting.
Unlike laser interstitial thermal therapy, which heats deep targets through an implanted fiber under magnetic resonance thermometry~\cite{medvid2015current}, the open cavity can be heated by a noncontact laser beam and monitored optically at its surface. Robotic lasers can position such a beam with sub-millimeter accuracy~\cite{lee2022laser}, but heat diffusing beyond each irradiated spot couples successive exposures, so the dose depends on their sequence and arrangement, not only on each exposure's parameters. Coordinating these exposures to deliver a prescribed dose throughout the target while sparing surrounding tissue remains a key challenge.

Prior work has modeled the tissue response to laser irradiation using finite-element methods~\cite{pacheco2026computational}, allowing feedback control of laser intensity to track a prescribed surface temperature at a single spot~\cite{pacheco2023losing, pacheco2024automatic}. To move from temperature tracking to dose control, we must account for how long tissue spends at elevated temperatures. \Acrfull{mpc} has been used to regulate cumulative exposure and deliver a prescribed dose with ultrasound transducers~\cite{arora2005minimum}. Most closely related,~\cite{muddassir2022model} used \acrshort{mpc} to deliver a prescribed thermal dose during robotic skin photorejuvenation, and~\cite{wu2025hierarchical} extended this to a hierarchical architecture where a multi-objective genetic algorithm set the spacing and dose of discrete irradiation points, and a local \acrshort{mpc} with online parameter adaptation regulated each point. Both regulated a pulsed Nd:YAG laser via pulse rate under thermal camera feedback and performed dose control along the surface under a single temperature limit, in phantom~\cite{muddassir2022model} and \textit{ex vivo} porcine tissue~\cite{wu2025hierarchical}, respectively. Closed-loop control of thermal dose throughout a volumetric tissue target has not yet been demonstrated for robotic laser therapy. Three features make this difficult: dose accumulates beneath the surface, where a camera cannot see; heat continues diffusing even post-actuation; and a volumetric model with thousands of states must be propagated and optimized within each control period.

We present \acrfull{trats}, a GPU-accelerated \acrshort{mpc} framework for closed-loop volumetric thermal dose control. \acrshort{trats} adapts \acrfull{rats}, a robotic laser surgery platform developed for volumetric resection~\cite{prakash2026see, prakash2025portable,wang2025sampling}, to heat tissue along a pre-planned scan path. We register a thermal camera with a fiducial-based homography and use its surface measurements to update a finite-element heat-diffusion model of the full volume, from which the controller adjusts laser power in real time. Unlike~\cite{muddassir2022model,wu2025hierarchical}, \acrshort{trats} estimates the unmeasured subsurface temperatures and regulates dose throughout the target volume, under spatially varying temperature limits inside and around it. It regulates the power of a continuous-wave laser along a fixed raster, relying on the conduction-coupled model to predict heat carried between passes, rather than separating exposures in time as in~\cite{wu2025hierarchical}.
Our contributions are:
\begin{itemize}
\item \textbf{Volumetric dose control} using real-time linear \acrshort{mpc}, driving each target node toward a setpoint temperature until it reaches its dose target, subject to spatially varying temperature limits throughout the tissue volume rather than at the tissue surface~\cite{muddassir2022model,wu2025hierarchical}.
\item \textbf{Model-based subsurface estimation} using a finite-element heat-diffusion model coupled with a steady-state Kalman filter, which infers the unmeasured subsurface temperatures from surface measurements.
\item \textbf{Thermal camera integration} into the \acrfull{oct}-guided \acrshort{rats} platform, mapping surface temperatures onto the finite-element mesh.
\item \textbf{Evaluation} in simulation, a thermally responsive tissue phantom, and \textit{ex vivo} porcine brain across three target geometries, with a physical analysis of how raster speed, line spacing, and setpoint govern dose delivery.
\end{itemize}

\section{Thermal Modeling and Estimation}\label{sec:lti}
\begin{figure}[!t]
    \centering
\begingroup
\definecolor{controlblue}{RGB}{35,80,112}
\definecolor{plantgray}{RGB}{95,88,77}
\begin{tikzpicture}[
    x=1mm, y=1mm,
    font=\rmfamily\fontsize{8}{9.2}\selectfont,
    line width=0.6pt,
    block/.style={draw=plantgray, fill=plantgray!4,
        rounded corners=0.8mm, minimum width=23mm,
        minimum height=10mm, align=center, inner sep=1mm},
    computational/.style={block, fill=white},
    signal/.style={-{Latex[length=1.5mm,width=1.1mm]}},
    lab/.style={inner sep=0.4mm, align=center,
        font=\rmfamily\fontsize{7.5}{8.6}\selectfont},
    input/.style={align=center, inner sep=0pt}
]
\path[use as bounding box] (-0.5,0) rectangle (86,-66);

\node[input] at (26,-4) {Treatment settings:\\setpoint, dose/volume, temperature limits};
\node[input] at (73,-4) {Fixed raster path};

\draw[pnpgreen, fill=pnpgreen!5, rounded corners=1mm]
    (0,-12) rectangle (54,-30);
\node[anchor=north west, inner sep=1mm, text=pnpgreen]
    at (0,-12) {\textbf{Plan:} model predictive control};
\node[computational, minimum width=17mm] (dose) at (11,-22)
    {Cumulative\\dose update};
\node[computational, minimum width=24mm] (opt) at (40,-22)
    {Weighted tracking\\optimization};
\draw[signal] (dose.east) -- (opt.west);
\node[lab, anchor=south] at (23.5,-20.7)
    {$\boldsymbol{\Gamma}_i,\boldsymbol{\Gamma}^{f}_i$};

\node[block,actred, fill=actred!5,text=actred] (plant) at (73,-34) {\textbf{Act:} Robot, laser/tissue\\ interaction};
\node[block, senseblue,fill=senseblue!5, minimum width=25mm,text=senseblue] (camera) at (73,-47)
    {\textbf{Sense:} Thermal camera\\+ Fiducial registration};
\node[computational,pnpgreen, fill=pnpgreen!5, minimum width=44mm, text=pnpgreen,anchor=west] (kf) at (0,-47)
    {\textbf{Predict:} Steady-state\\Kalman filter};

\draw[signal] (26,-7.5) -- (26,-12);
\draw[signal] (73,-6.5) -- (plant.north);
\fill[black] (73,-22) circle (0.45);
\draw[signal] (73,-22) -- (54,-22);

\draw[signal] (plant.south) -- (camera.north);
\draw[signal] (camera.west) -- node[lab, above=0.2mm]
    {Surface temp.\\$\vec{y}_i$} (kf.east);


\node[lab, anchor=east] at (40.5,-36) {Laser\\power\\$P_{i+1}$};
\fill[black] (41,-34) circle (0.45);
\draw[signal] (41,-30) -- (41,-42);
\draw[signal] (41,-34) -- (plant.west);

\draw[signal] (15,-42) -- (15,-27);
\fill[black] (15,-34) circle (0.5);
\draw[signal] (15,-34) -- (30,-34) -- (30,-27);
\node[lab, anchor=west] at (0,-36)
    {Volumetric\\temperature\\estimate $\hat{\vec{d}}_i$};

\end{tikzpicture}
\endgroup
    \vspace{-50pt}
    \caption{\textbf{Closed-loop control architecture.} \textbf{Sense:} the thermal camera measures the surface temperature, $\vec{y}_i$. \textbf{Predict:} a Kalman filter estimates the volumetric temperature, $\hat{\vec{d}}_i$. \textbf{Plan:} the \acrshort{mpc} updates each node's dose and objective weight and chooses the laser power. \textbf{Act:} the robot applies it at the next point on the fixed raster.}
    \label{fig:methods_workflow}
\end{figure}
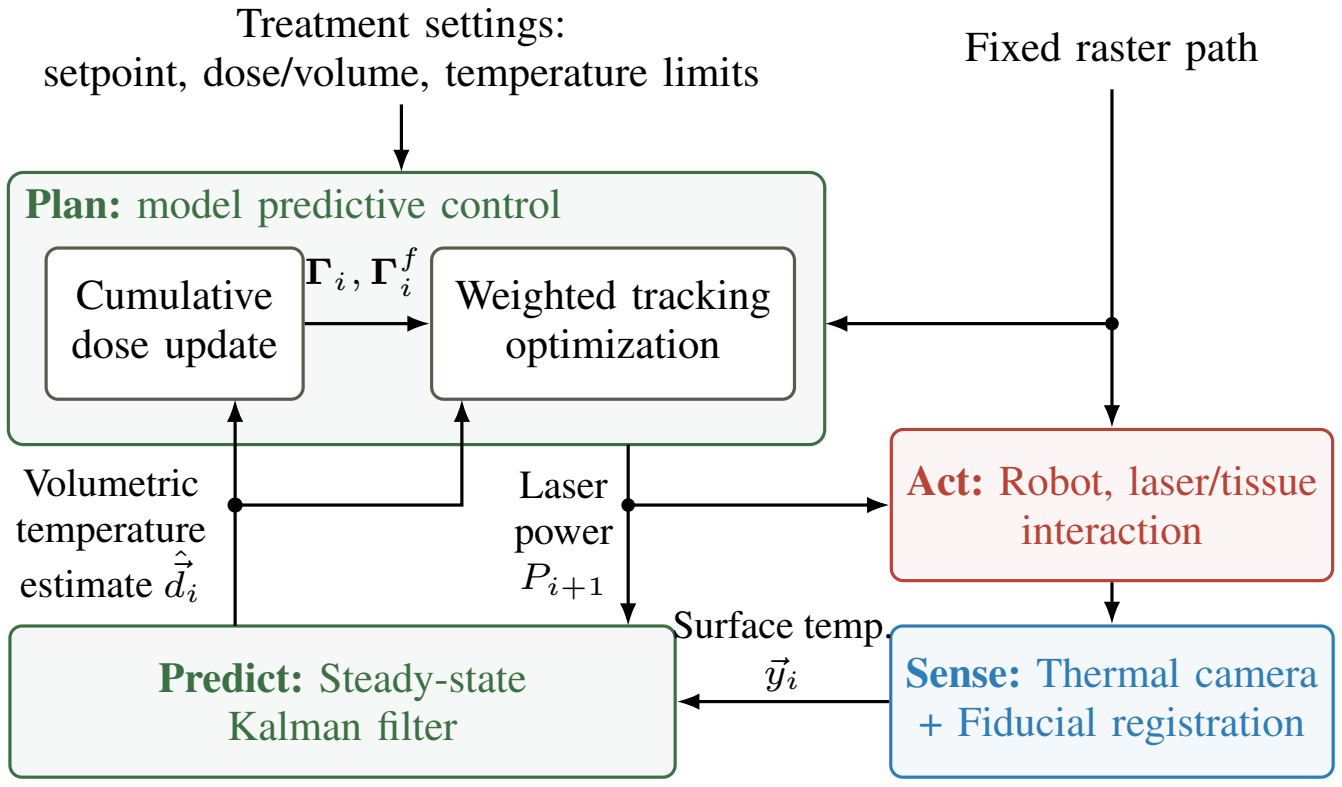

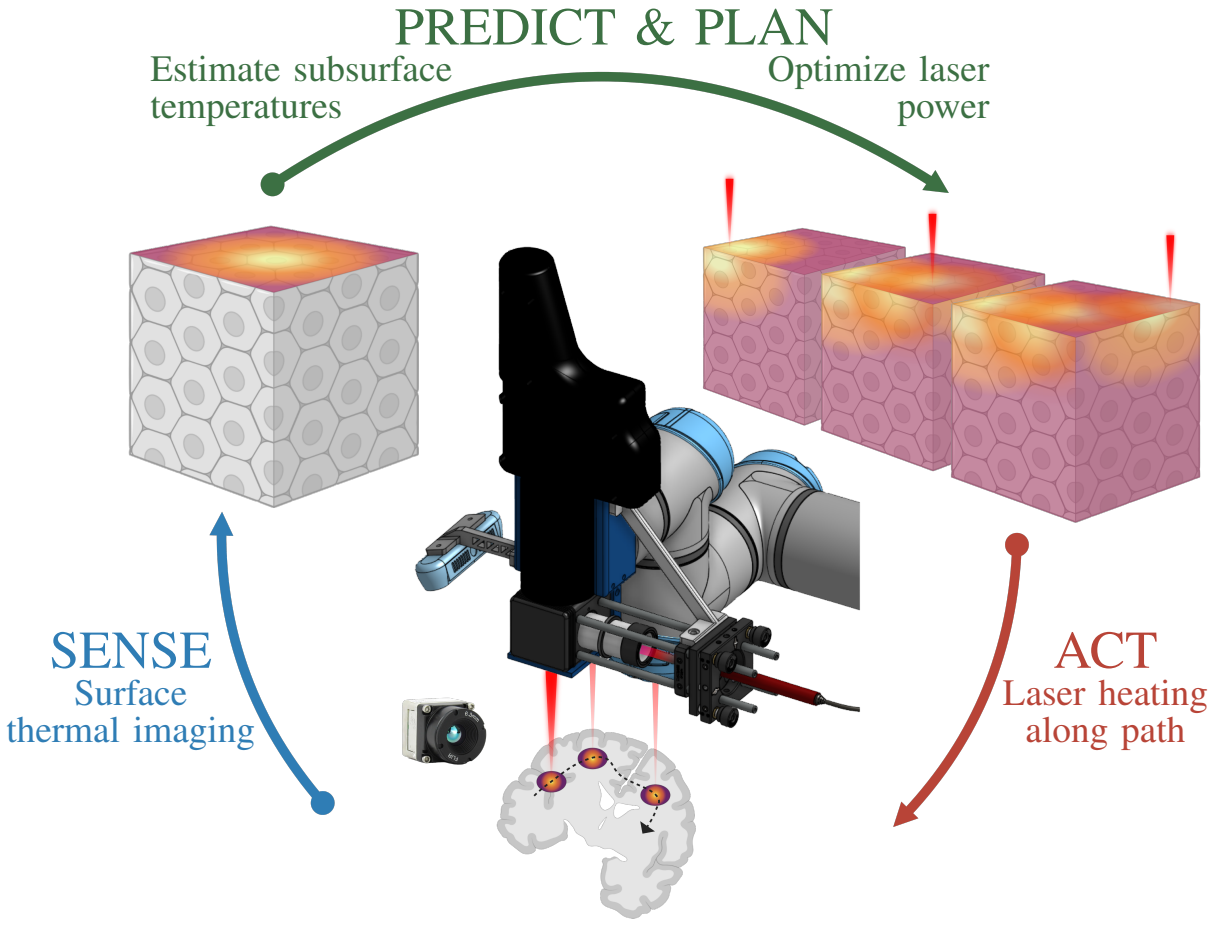
\begin{figure}[h]
    \centering
    \vspace{10pt} 
    \hspace{20pt}\begin{overpic}[width=0.8\columnwidth]{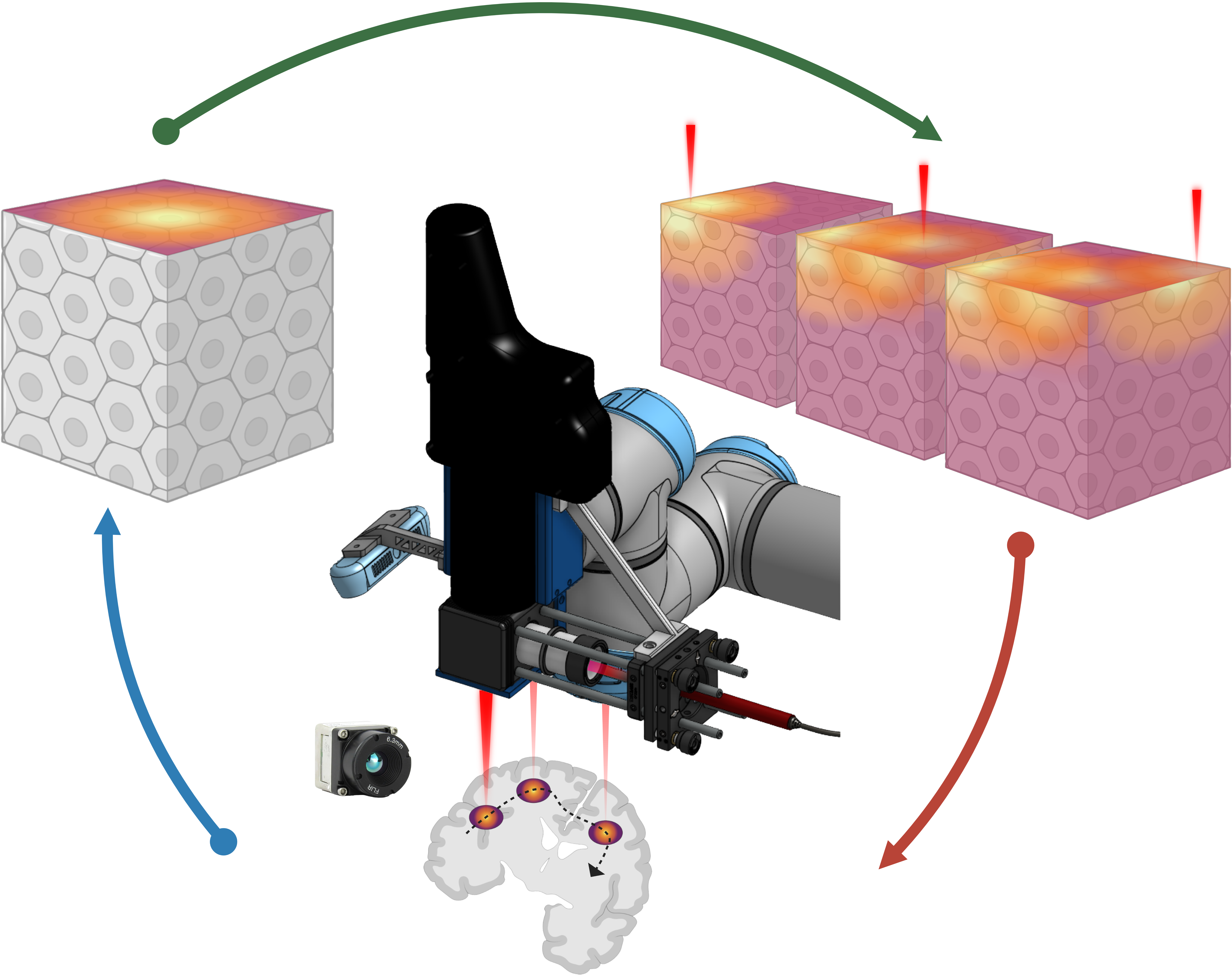}
\put(-21,20){\parbox{3cm}{\centering  \textcolor{senseblue}{SENSE} \\[-5pt] \textcolor{senseblue}{\scriptsize Surface}\\[-5pt]\textcolor{senseblue}{\scriptsize thermal imaging}}}
\put(70,20){\parbox{3cm}{\centering \textcolor{actred}{ACT} \\[-5pt] \textcolor{actred}{\scriptsize Laser heating}\\[-5pt]\textcolor{actred}{\scriptsize along path}}}
\put(10,82){\parbox{5cm}{\centering \textcolor{pnpgreen}{PREDICT \& PLAN} }}
\put(02,76){\parbox{3cm}{ \textcolor{pnpgreen}{\scriptsize Estimate subsurface}\\[-5pt]\textcolor{pnpgreen}{\scriptsize temperatures}}}
\put(38,76){\parbox{3cm}{\raggedleft \textcolor{pnpgreen}{\scriptsize Optimize laser}\\[-5pt]\textcolor{pnpgreen}{\scriptsize power}}}

\end{overpic}
    \vspace{-2mm} 
    \caption{\textbf{\acrshort{rats} platform:} A \qty{1060}{\nm}, \qty{10}{\W} multimode continuous-wave surgical laser (Crystal Laser, NV, USA) is coaxially aligned with a \qty{1310}{\nm} spectral-domain \acrshort{oct} scanner through a dichroic mirror, and an Intel RealSense D435i RGB-D camera (Intel, CA, USA) provides scene reconstruction~\cite{prakash2026see}. All components are mounted on a UR5e 6-DoF robotic arm (Universal Robots, Denmark). An externally mounted FLIR Boson+ radiometric thermal camera (Teledyne, CA, USA) is added to measure surface temperature~\cite{biorender_fig1}.}
    \label{fig:rats_platform}
\end{figure}

The control loop in \Cref{fig:methods_workflow} combines volumetric temperature estimation, dose-dependent objective weights, and laser power control. The tissue temperature $T(\vec{x},t)$ at position $\vec{x}$ and time $t$ evolves according to the Pennes bioheat equation~\cite{niemz2019laser,pennes1948analysis},
\begin{equation}
  c_v \frac{\partial T}{\partial t}
  = \nabla \cdot \left(k \nabla T\right)
  + \rho_b c_b \omega_b \left(T_a - T\right) + q_m + S,
  \label{eq:pennes}
\end{equation}
where $c_v$ is the volumetric heat capacity, $k$ the thermal conductivity, $\rho_b$, $c_b$, and $\omega_b$ the density, specific heat, and perfusion rate of blood, $T_a$ the arterial temperature, $q_m$ the metabolic heat generation, and $S(\vec{x},t)$ the volumetric heat source from the laser. \textit{Ex vivo} tissue and phantoms have neither blood flow nor metabolism, so we set $\omega_b = q_m = 0$. Both terms are affine in $T$: \textit{in vivo}, they would add a diagonal term and a constant to the matrices of~\Cref{sec:statespace}, leaving the estimator and the convex control problem unchanged. For a Gaussian beam attenuated according to the Beer--Lambert law~\cite{lee2022laser, niemz2019laser}, the laser deposits heat $S = \mu_\mathrm{e} I$, with irradiance
\begin{equation}
  I = \frac{2P(t)}{\pi w(z)^2}
      \exp\!\left(-\frac{2r^2}{w(z)^2} - \mu_\mathrm{e} z\right),
  \label{eq:fluence}
\end{equation}
where $P$ is the laser power, $r$ the radial distance from the beam axis at the laser position $(x^L, y^L)$, $z$ the depth along the beam axis, $w(z)$ the $1/e^2$ beam radius set by the focal radius $w_0$ and the focal offset~\cite{lee2022laser}, and $\mu_\mathrm{e}$ an effective attenuation coefficient. At \qty{1060}{\nm}, water and hemoglobin absorb weakly, and scattering exceeds absorption by more than an order of magnitude in soft tissue (reduced scattering coefficient $\mu_s' \approx$~\qtyrange[per-mode=power]{4}{9}{\per\cm} versus absorption coefficient $\mu_a \approx$~\qtyrange[per-mode=power]{0.1}{0.25}{\per\cm} for brain~\cite{jacques2013optical}). Rather than model light transport explicitly, we fit $w_0$ and $\mu_\mathrm{e}$ to experimentally measured temperature rises (\Cref{sec:param_id}), where $w_0$ absorbs the lateral broadening from scattering, and $\mu_\mathrm{e}$ models the combined absorption and scattering losses with depth, as well as surface reflection. The term $\mu_\mathrm{e}$ is therefore an effective parameter, not the tissue's absorption coefficient.

\subsection{Finite-Element Volume Simulation}
Following~\cite{pacheco2025towards}, we solve the heat equation with the finite-element method using trilinear shape functions, which gives the nodal temperatures, $\vec{d}$, through
\begin{equation}\label{eq:fem}
\begin{aligned}
c_v\mathbf{M}\dot{\vec{d}}+k\mathbf{K}\vec{d}
    &= h\left(\vec{F}_qT_{\infty}-\mathbf{Q}\vec{d}\right)\\
    &\quad +h\mathbf{F}_\mathrm{conv}\vec{T}+k\mathbf{F}_k\vec{T}
        +\mathbf{F}_\mathrm{int}\vec{S}(t).
\end{aligned}
\end{equation}
Here, $\mathbf{M}$ and $\mathbf{K}$ are the assembled thermal mass and conductance matrices. Surfaces exposed to air have a convective boundary with heat transfer coefficient $h$ and ambient temperature $T_{\infty}$ (the $\mathbf{Q}$ and $\vec{F}_q$ terms); surfaces in contact with a heat sink have a Dirichlet condition (the $\mathbf{F}_k$ term), imposed by prescribing their nodal temperatures. The vector $\vec{T}$ holds all nodal temperatures, $\vec{d}$ holds the non-Dirichlet ones, and $\mathbf{F}_\mathrm{conv}$ accounts for the nodes where a convective surface meets a Dirichlet boundary. Finally, the source vector, $\vec{S}(t)$, holds $S$ from \Cref{eq:fluence} at each node position $\vec{x}_j$, $[\vec{S}(t)]_j=S(\vec{x}_j,t)$, and $\mathbf{F}_\mathrm{int}$ maps it to nodal heat inputs.

\subsection{Discrete-Time State-Space Model}\label{sec:statespace}
To separate the laser input from the boundary terms, we write \Cref{eq:fem} as
\begin{equation*}
    \mathbf{M}_{t}\dot{\vec{d}}+\mathbf{K}_{t}\vec{d} = \vec{F}_c + \mathbf{F}_\mathrm{int}\vec{S}(t),
\end{equation*}
where $\mathbf{M}_t=c_v\mathbf{M}$, $\mathbf{K}_{t}=k\mathbf{K}+h\mathbf{Q}-h\mathbf{F}_\mathrm{conv}^{\mathrm{ND}}-k\mathbf{F}_{k}^{\mathrm{ND}}$, and $\vec{F}_c=h\vec{F}_qT_{\infty}+\bigl(h\mathbf{F}_\mathrm{conv}^{\mathrm{D}}+k\mathbf{F}_{k}^{\mathrm{D}}\bigr)\vec{T}^{\mathrm{D}}$ is constant. The superscripts ND and D denote the columns of a matrix that multiply the non-Dirichlet nodes, $\vec{d}$, and the fixed Dirichlet temperatures, $\vec{T}^{\mathrm{D}}$, respectively.

Integrating this system over a time step $\Delta t$ with the trapezoidal (Crank--Nicolson) rule, as in~\cite{pacheco2025towards}, and eliminating $\dot{\vec{d}}$ gives the single-state model
\begin{equation}\label{eq:discSS}
    \vec{d}_{i+1}=\mathbf{A}\vec{d}_i+\mathbf{B}\vec{S}_{i+1}+\vec{C}_i,
\end{equation}
with $\mathbf{A}=\mathbf{L}_{+}^{-1}\mathbf{L}_{-}$, $\mathbf{B}=\tfrac{\Delta t}{2}\mathbf{L}_{+}^{-1}\mathbf{F}_\mathrm{int}$, $\vec{C}_i=\tfrac{\Delta t}{2}\mathbf{L}_{+}^{-1}\bigl(2\vec{F}_c+\mathbf{F}_\mathrm{int}\vec{S}_i\bigr)$, and $\mathbf{L}_{\pm}=\mathbf{M}_t\pm\tfrac{\Delta t}{2}\mathbf{K}_t$. Here, $\vec{d}_i$ holds the non-Dirichlet nodal temperatures at time $t_i=i\,\Delta t$, and $\vec{S}_i=\vec{S}(t_i)$. The term $\vec{C}_i$ depends only on the previous input, $\vec{S}_i$, so it is known at step $i$.

Since $S{\propto}P$, we can precompute the unit-power source vector $\vec{S}^{\mathbf{1}}_i$ by evaluating \Cref{eq:fluence} at the $i^{th}$ laser position with $P{=}\qty{1}{\W}$. Then $\vec{S}_i{=}\vec{S}^{\mathbf{1}}_iP_i$, so \Cref{eq:discSS} becomes
\begin{equation*}
    \vec{d}_{i+1}=\mathbf{A}\vec{d}_i+\mathbf{B}\vec{S}^{\mathbf{1}}_{i+1}P_{i+1}+\vec{C}_i,
\end{equation*}
in which the scalar laser power, $P_{i+1}$, is the only unknown.

\subsection{Subsurface Temperature Estimation}\label{sec:kalman_background}
The thermal camera observes only the surface, so we estimate the full state, $\vec{d}$, with a steady-state Kalman filter~\cite{ribeiro2004kalman}. The thermal camera measures $\vec{y}_i=\mathbf{H}\vec{d}_i+\boldsymbol{\nu}_i$, where the selector matrix $\mathbf{H}$ picks out the observed surface nodes and $\boldsymbol{\nu}_i$ is zero-mean measurement noise with covariance $\mathbf{V}$. We model the dynamics in \Cref{eq:discSS} as subject to additive process noise with covariance $\mathbf{W}$~(\Cref{sec:noise_char}). At each time step, the prediction step propagates the estimate, $\hat{\vec{d}}_i$, with the known input to give the a priori estimate $\hat{\vec{d}}^{-}_{i+1}$, and the correction step updates it with the measured surface temperatures through a fixed gain, $\mathbf{K}_\mathrm{ss}$, with
\begin{align*}
    \hat{\vec{d}}^{-}_{i+1} &= \mathbf{A}\hat{\vec{d}}_i+\mathbf{B}\vec{S}_{i+1}+\vec{C}_i,\\
    \hat{\vec{d}}_{i+1} &= \hat{\vec{d}}^{-}_{i+1}+\mathbf{K}_\mathrm{ss}\left(\vec{y}_{i+1}-\mathbf{H}\hat{\vec{d}}^{-}_{i+1}\right).
\end{align*}

Because $\mathbf{A}$, $\mathbf{H}$, $\mathbf{V}$, and $\mathbf{W}$ are constant and the laser input enters only additively, the a priori error covariance converges to the unique solution $\boldsymbol{\Sigma}$ of the discrete algebraic Riccati equation, at which point the gain is constant, $\mathbf{K}_\mathrm{ss}=\boldsymbol{\Sigma}\mathbf{H}^{\top}(\mathbf{H}\boldsymbol{\Sigma}\mathbf{H}^{\top}+\mathbf{V})^{-1}$~\cite[Eqs.~(4.57)--(4.58)]{ribeiro2004kalman}. We compute $\mathbf{K}_\mathrm{ss}$ once offline rather than propagating a dense covariance with one row and column per state ($\sim\!10^4$) at every step, which keeps each step fast enough to act on the full estimated state.

\subsection{Thermal Dose Model}
Thermally induced biological effects are commonly quantified by cumulative equivalent minutes at \qty{43}{\celsius} (CEM43)~\cite{sapareto1984thermal}. For a node with temperature $T_i$ at time step $i$, the dose accumulates as
\begin{equation}\label{eq:cem43}
    c_{i+1}=c_i+R(T_{i+1})^{\,43-T_{i+1}}\,\Delta t,\qquad c_0=0,
\end{equation}
\begin{equation*}
    R(T) = \begin{cases}
        0 & T \leq \qty{39}{\celsius},\\
        0.25 & \qty{39}{\celsius}<T < \qty{43}{\celsius},\\
        0.5 & T \geq \qty{43}{\celsius},
    \end{cases}
\end{equation*}
where $\Delta t$ is in minutes (\Cref{eq:cem43} is a right-endpoint rectangle rule). The dose does not affect the dynamics, so it is accumulated separately at every non-Dirichlet node from the estimate  $\hat{\vec{d}}_{i+1}$, giving the stacked dose vector $\vec{c}_{i}$. A node held at constant $T$ reaches dose $c$ after $c\,2^{43-T}$ minutes for $T\geq\qty{43}{\celsius}$ and $c\,4^{43-T}$ minutes below: \qty{0.5}{\minute} CEM43 takes about \qty{1}{\second} at \qty{48}{\celsius} but \qty{8}{\minute} at \qty{41}{\celsius}.

\section{Model Predictive Control Formulation}

\subsection{Objective and Constraints}
Thermal therapy aims to deliver a target dose, $\vec{c}_\mathrm{target}$, without exceeding a temperature limit in nearby tissue. Target doses are application specific, from below \qty{1}{\minute} CEM43 for increased \acrshort{bbb} permeability to above \qty{240}{\minute} CEM43 for hepatic hyperthermia~\cite{yarmolenko2011thresholds}. Defining the temperature error $\vec{e}_k=\vec{d}_k-\vec{d}_\mathrm{target}$, the controller minimizes, over an $N$-step horizon, 
\begin{equation*}
    J(t_i)=\vec{e}_{i+N}^{\top}\boldsymbol{\Gamma}^{f}_i\vec{e}_{i+N}+\sum_{j=1}^{N-1}\vec{e}_{i+j}^{\top}\boldsymbol{\Gamma}_i\vec{e}_{i+j},
\end{equation*}
with diagonal terminal and running weights $\boldsymbol{\Gamma}^{f}_i$ and $\boldsymbol{\Gamma}_i$, updated at each step as
\begin{equation*}
    \boldsymbol{\Gamma}_{i+1}=\boldsymbol{\Gamma}_i\boldsymbol{\Lambda}_i,\quad
    \boldsymbol{\Gamma}^{f}_{i+1}=\boldsymbol{\Gamma}^{f}_i\boldsymbol{\Lambda}_i,\quad
    \boldsymbol{\Lambda}_i=\operatorname{diag}\left(\vec{c}_i<\vec{c}_\mathrm{target}\right).
\end{equation*}
Because dose accumulates faster at higher temperature, the setpoint, $\vec{d}_\mathrm{target}$, lies just below the spatially varying temperature limit, $\vec{d}_\mathrm{max}$, which is high inside the target and low in the surrounding tissue. Both weights start at 1 for target nodes and 0 elsewhere, so the limit, not the objective, protects surrounding tissue, and $\boldsymbol{\Lambda}_i$ removes each node from the cost once it reaches its target dose. Tracking temperature instead of the dose, which is exponential in temperature, keeps the problem a convex quadratic program. We omit an input penalty, as laser energy is not a clinical concern. The full problem, solved in a receding-horizon fashion from the current state estimate (\Cref{sec:mpc_design}), is
\begin{equation*}
\begin{aligned}
    \min_{P_{i+1},\dots,P_{i+N}}\quad &J(t_i)\\
    \mathrm{s.t.}\quad &\vec{d}_{i}=\hat{\vec{d}}_i,\\
    &\vec{d}_{k+1}=\mathbf{A}\vec{d}_k
        +\mathbf{B}\vec{S}^{\mathbf{1}}_{k+1}P_{k+1}+\vec{C}_k,\\
    &\vec{d}_{k+1}\leq\vec{d}_\mathrm{max},\\
    &0\leq P_{k+1}\leq P_\mathrm{max},
\end{aligned}
\end{equation*}
for $k=i,\dots,i+N-1$, where $P_\mathrm{max}$ is the maximum laser power and $\vec{C}_k$ is the known term of \Cref{eq:discSS}, which for $k=i$ contains the already applied power, $P_i$. With a single scalar input per step, the problem has only $N$ decision variables but on the order of $10^4N$ state constraints, so most of the work is the dense prediction and constraint evaluation, which parallelizes well on a GPU.

\section{System Design and Calibration}

Experiments used the \acrshort{rats} platform~\cite{prakash2026see} with an added thermal camera for surface-temperature feedback~(\Cref{fig:rats_platform}). The design follows from the resection-cavity application (\Cref{sec:intro}): the open cavity gives the thermal camera a direct view of the tissue surface, the free beam heats that surface without contact, and at \qty{1060}{\nm}, the optical properties of brain~\cite{jacques2013optical} imply a penetration depth of several millimeters (\Cref{sec:discussion}), enough to heat the full depth of a shallow resection margin.

\subsection{Phantom Fabrication}
Parameter identification and thermal model validation used agarose tissue phantoms modified from Prakash et al.~\cite{prakash2026see}, which prioritize optical over mechanical fidelity~\cite{prakash2023brain}. Each contained $2.7\%$ (w/w) agarose as the structural matrix and $1.2\%$ (w/w) Intralipid solution for optical scattering, with the balance composed of distilled water. To mark coagulation independently of the thermal camera, egg white, which opacifies at coagulation temperature, was added at $37.3\%$ (w/w)~\cite{divkovic2007thermal, lafon2005gel}. India ink was added at $0.03\%$ (w/w) to increase the phantom's optical absorption coefficient, $\mu_a$, bringing it closer to that of human tissue at \qty{1060}{\nm}, and one drop of blue food dye per \qty{100}{\mL} increased the egg white's visual contrast.

\subsection{Hardware Calibration}
The \acrshort{rats} extrinsic calibration followed~\cite{prakash2026see}; only the thermal camera needed new calibration. A cold, 3D-printed \qtyproduct{5 x 5}{\cm} square fiducial, whose corners match those of the simulated top surface, was placed in the workspace, where it contrasts strongly in the thermal image. From one frame, we manually selected its corners and computed the homography to a $200\times200$ pixel grid (\qty{0.25}{\mm} spacing) with OpenCV's \texttt{findHomography}~\cite{bradski2000opencv}. During experiments, each frame was warped with \texttt{warpPerspective} and bilinearly sampled at the surface nodes, giving $\vec{y}_i$ (\Cref{sec:kalman_background}).

\subsection{Parameter Identification}\label{sec:param_id}
\begin{table}[!t]
\caption{Estimated Tissue and Phantom Parameters}
\label{tab:tissue_params}
\centering
\begin{tabular}{l l cc}
\toprule
\textbf{Parameter} & \textbf{Unit} & \textbf{Phantom} & \textbf{Porcine Brain} \\
\midrule
$k$   & \unit{\W\per\cm\per\celsius}        & $0.01061 \pm 0.000029$ & $0.0124 \pm 0.0013$ \\
$c_v$ & \unit{\J\per\cubic\cm\per\celsius} & 3.9                     & 3.9 \\
$\mu_\mathrm{e}$ & \unit{\per\cm}                  & $1.1438 \pm 0.0023$     & $0.473 \pm 0.024$ \\
$h$   & \unit{\W\per\square\cm\per\celsius} & $0.00141 \pm 0.000053$ & $0.0001$ \\
$w_0$ & \unit{\cm}                        & $0.44194 \pm 0.00053$   & $0.540 \pm 0.012$ \\
\bottomrule
\end{tabular}
\end{table}

To identify tissue parameters, we heated single points on a phantom under thermal imaging. Five \qty{10}{\second} single-point heating cycles were performed at duty cycles of \qtylist{10;20;30;40;50}{\percent}, each followed by \qty{10}{\second} of cooling. The temperature history was recorded at the surface center and at a point approximately \qty{2}{\mm} away, and the laser--tissue parameters $k, \mu_\mathrm{e}, h,$ and $w_0$ were fit to the finite-element model (\Cref{tab:tissue_params}) by minimizing weighted squared differences between measured and simulated surface-temperature rises. We repeated this on porcine brain for controller design. Each fit's local covariance was estimated from the optimizer's residual Jacobian and residual variance. 
Parameter fitting used a modal implementation of the finite-element model with exact temporal integration under piecewise-constant laser power and bounded trust-region least squares in log-parameter space. Laser power was fixed from calibration, and \(c_v\) was held at \qty{3.9}{\J\per\cubic\cm\per\celsius}, because the surface recordings weakly distinguish $c_v$ from conductivity and absorption, making simultaneous estimation poorly constrained. 

\subsection{Kalman Noise Characterization}\label{sec:noise_char}
We set the measurement noise covariance, $\mathbf{V}$, to the pixelwise temperature variance of the thermal camera viewing a thermally uniform surface for \qty{30}{\second}. For the process noise covariance, $\mathbf{W}$, we recorded a raster scan on a phantom, computed the residual between the model's one-step surface prediction and the next camera measurement, subtracted $\mathbf{V}$, and extrapolated the resulting surface covariance to the subsurface nodes.

\subsection{MPC Design Choices}\label{sec:mpc_design}
The laser power is bounded by $P_\mathrm{max}=\qty{9.48}{\W}$, the measured output at $100\%$ duty cycle, slightly below the laser's nominal \qty{10}{\W} rating. The control step, $\Delta t=\qty{0.2}{\second}$, is set by the maximum heating rate within the tissue. At the hottest node, conduction and convection only remove heat, so the temperature rises by at most $S_\mathrm{max}/c_v=2\mu_\mathrm{e}P_\mathrm{max}/(\pi w_0^2 c_v)$. Between power updates, the temperature can thus rise by at most about \qty{0.5}{\celsius} for the fitted brain parameters and \qty{1.8}{\celsius} for the more strongly absorbing phantom (\Cref{tab:tissue_params}), both within the \qty{2}{\celsius} margin between the \qty{48}{\celsius} setpoint and \qty{50}{\celsius} limit (\Cref{sec:exp_setup}). The horizon, $N=8$ steps (\qty{1.6}{\second}), is the longest solvable within $\Delta t$ on our hardware; its effect on violations is discussed in \Cref{sec:discussion}. The quadratic program is formulated in batch form, stacking the predicted states over the horizon as an affine function of the power sequence, and solved with the alternating direction method of multipliers~\cite{boyd2011distributed}. The controller was implemented in PyTorch and executed on an NVIDIA RTX 3070 Ti, and each control loop took \qty{0.131}{\s} on average, within the \qty{0.2}{\s} time step.

\section{Experimental Evaluation}

\subsection{Experimental Setup}\label{sec:exp_setup}
\begin{figure}[t]
    \centering
    \includegraphics[width=\linewidth]{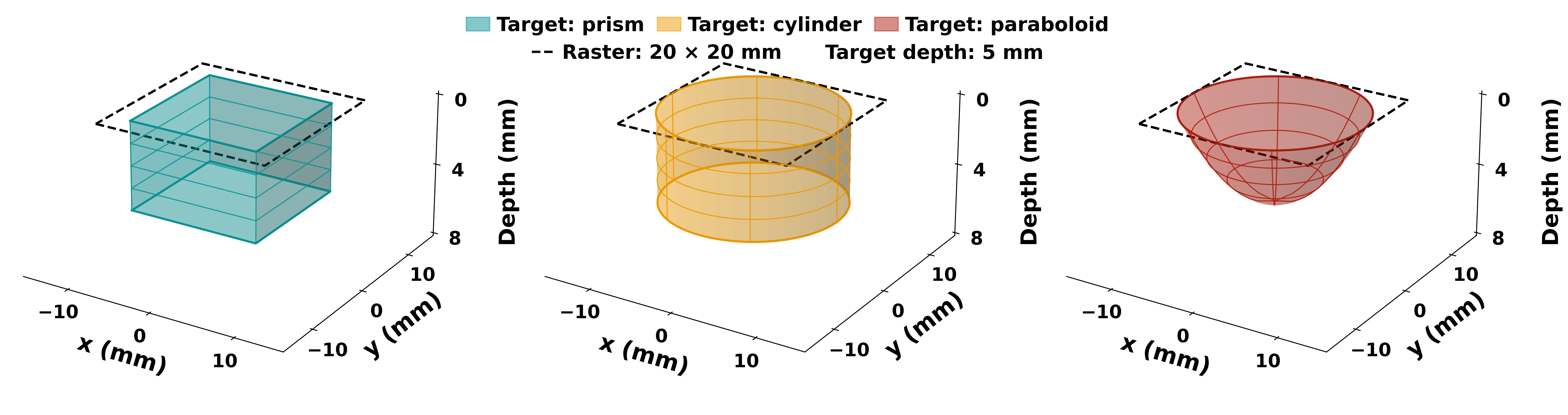}
    \caption{\textbf{Target geometries:} Rectangular prism (\qtyproduct{15 x 15}{\mm} footprint), cylinder (\qty{10}{\mm} radius), and paraboloid (\qty{10}{\mm} surface radius). All targets extend \qty{5}{\mm} deep.}
    \label{fig:thermal_targets}
\end{figure}

Dose delivery was tested on three targets (\Cref{fig:thermal_targets}): a \qtyproduct{1.5 x 1.5 x 0.5}{\cm} rectangular prism, and a cylinder and a paraboloid, each \qty{1}{\cm} in radius and \qty{0.5}{\cm} deep; the paraboloid tapers with depth. Each test used a \qtyproduct{5 x 5 x 1.5}{\cm} volume discretized into a $17 \times 17 \times 31$ node nonuniform mesh, refined around the \qtyproduct{2 x 2}{\cm} raster region. The bottom surface, in contact with a plastic mounting plate, was a Dirichlet boundary at room temperature, \qty{21}{\celsius}; all other surfaces were convective with $T_\infty=\qty{21}{\celsius}$. The initial temperature was taken as uniform from a thermal camera frame.
At baseline, the target dose was \qty{0.5}{\minute} CEM43. The limit was \qty{50}{\celsius} inside the target, a value common in clinical laser interstitial thermal therapy~\cite{medvid2015current} and \qty{10}{\celsius} below immediate coagulative necrosis, and \qty{39}{\celsius} outside, below which no dose accumulates (\Cref{eq:cem43}), with a linear taper between the two (\Cref{fig:exp_constraint}). The setpoint was \qty{48}{\celsius}, \qty{2}{\celsius} below the limit, because dose rate doubles with each degree above \qty{43}{\celsius}. The raster used \qty{1}{\mm} line spacing, comparable to the \qty{0.9}{\mm} nominal spot; because the effective heating radius is far larger, each point was heated over about ten neighboring lines. The speed was \qty{1}{\mm\per\s}, the slowest at which the precomputed source vectors, one per control step, fit in memory; a scan then lasted about \qty{420}{\s}.

\subsection{Thermal Model Validation}\label{sec:subsurface_validation}

\begin{figure}[t]
    \centering
    \begin{tikzpicture}
        \node[anchor=south west, inner sep=0] (image) at (0,0) {
            \includegraphics[width=0.8\linewidth]
            {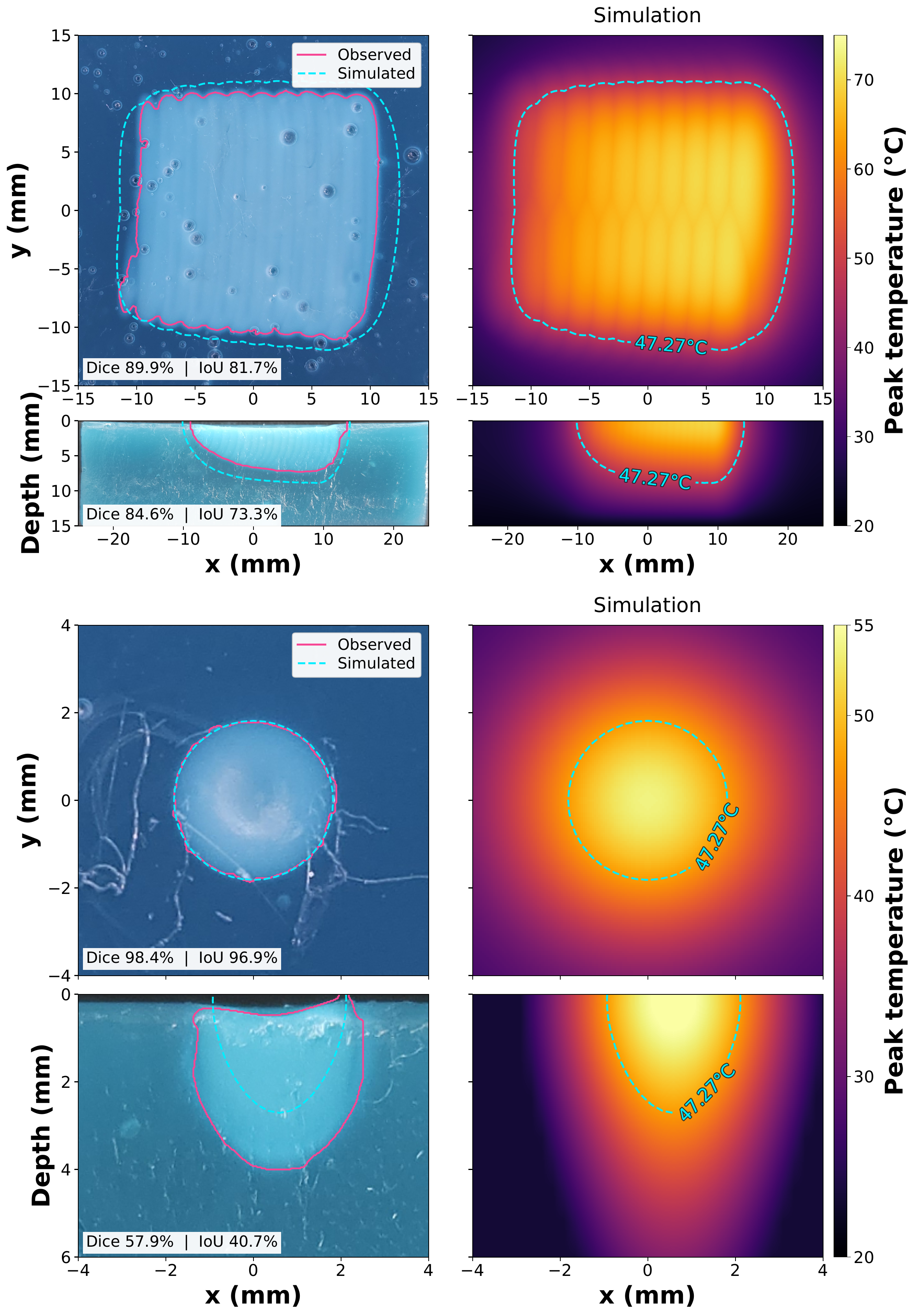}
        };

        \begin{scope}[
            x={(image.south east)},
            y={(image.north west)}
        ]
            \foreach \letter/\xx/\yy in {
                a/0.093/0.968,
                b/0.524/0.968,
                c/0.093/0.675,
                d/0.524/0.675,
                e/0.093/0.520,
                f/0.524/0.520,
                g/0.093/0.240,
                h/0.524/0.240
            } {
                \node[
                    anchor=north west,
                    fill=white,
                    inner sep=1.5pt,
                    font=\small\bfseries
                ] at (\xx,\yy) {(\letter)};
            }

        \end{scope}
    \end{tikzpicture}
\caption{\textbf{Thermal model comparison:} (a, c, e, g)~Top-surface (a, e) and cross-sectional (c, g) photographs with observed coagulation boundaries (pink) and simulated \qty{47.27}{\celsius} isotherms (cyan dashed); (b, d, f, h)~corresponding simulated peak-temperature fields. (a)--(d)~Raster irradiation at \qty{1}{\mm\per\s} with \qty{1}{\mm} spacing. (e)--(h)~Stationary irradiation at \qty{60}{\percent} duty cycle for \qty{10}{\s}; the simulated cross-section is translated horizontally to align its centroid with the observed region. Agreement scores are given in \Cref{sec:subsurface_validation}.} \label{fig:isotherm_raster_single_shot} \end{figure}

\subsubsection{Subsurface Isotherm Comparison}
To assess temperature predictions below the surface where thermal camera readings are unavailable, we compare predicted to actual isotherm locations in phantom tissue. All isotherm tests used phantoms from a single batch. To begin, we determined that the coagulation threshold was \qty{47.27}{\celsius} from a single-point exposure. This was both the surface temperature recorded at the visible coagulation boundary and the simulated peak temperature at that boundary.

We compared the predicted \qty{47.27}{\celsius} peak-temperature isotherm with the observed boundary at the surface and in cross-section, for both the single-point exposure and a full raster scan. Agreement was scored with Dice and \acrfull{iou} scores (\Cref{fig:isotherm_raster_single_shot}). For the raster scan, these were 89.9\% and 81.7\% at the surface and 84.6\% and 73.3\% in cross-section. For the single-point exposure, surface agreement was higher (98.4\% and 96.9\%), but cross-sectional agreement was lower (57.9\% and 40.7\%). We treat the raster cross-section as the primary subsurface result, since it matches the scan used in the control experiments.

\subsubsection{Kalman Filter Validation}
\begin{figure}[!h]
    \centering
    \vspace{-2mm} 
    \includegraphics[width=\linewidth]{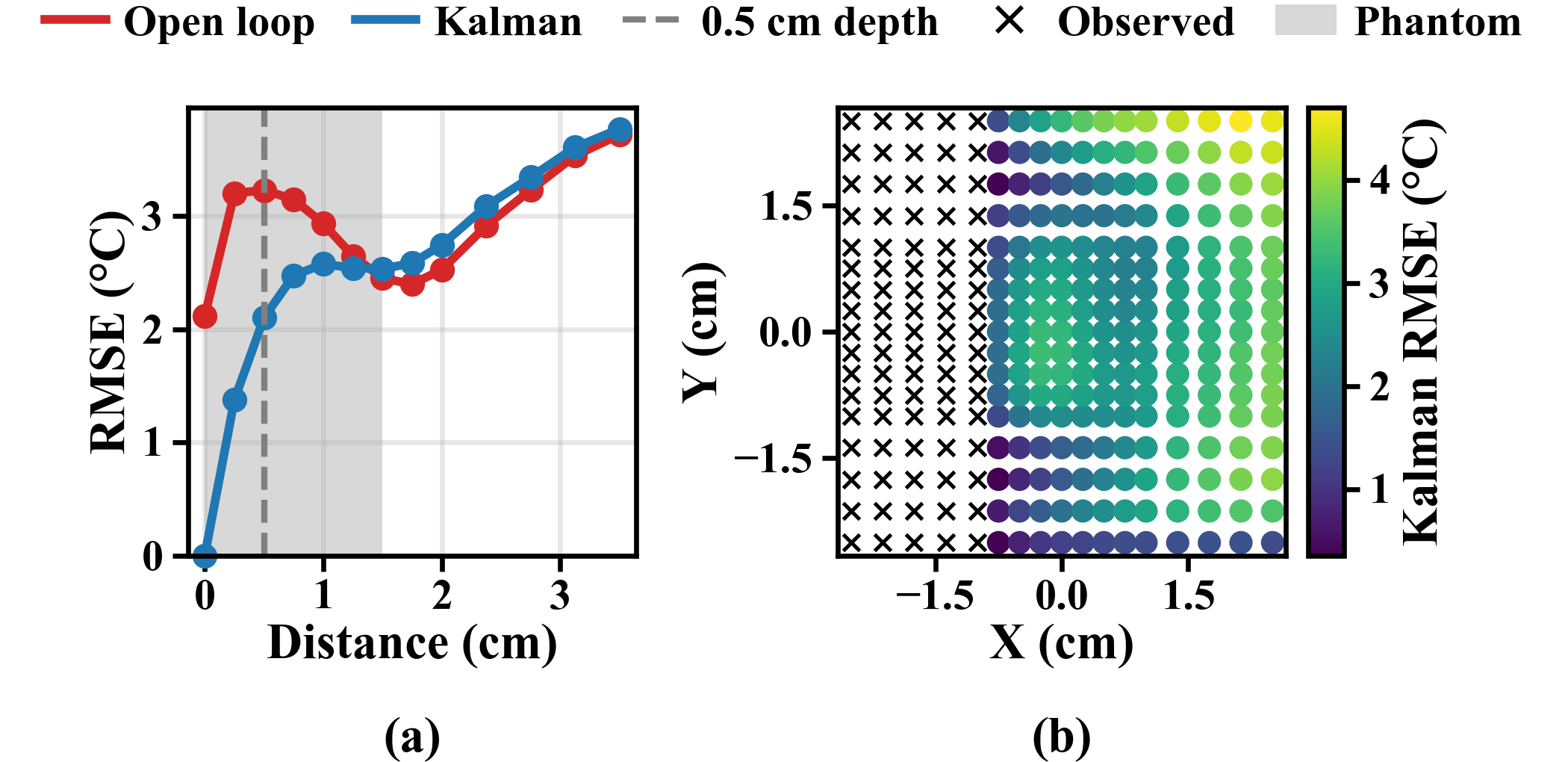}\\[1mm]
    \includegraphics[width=\linewidth]{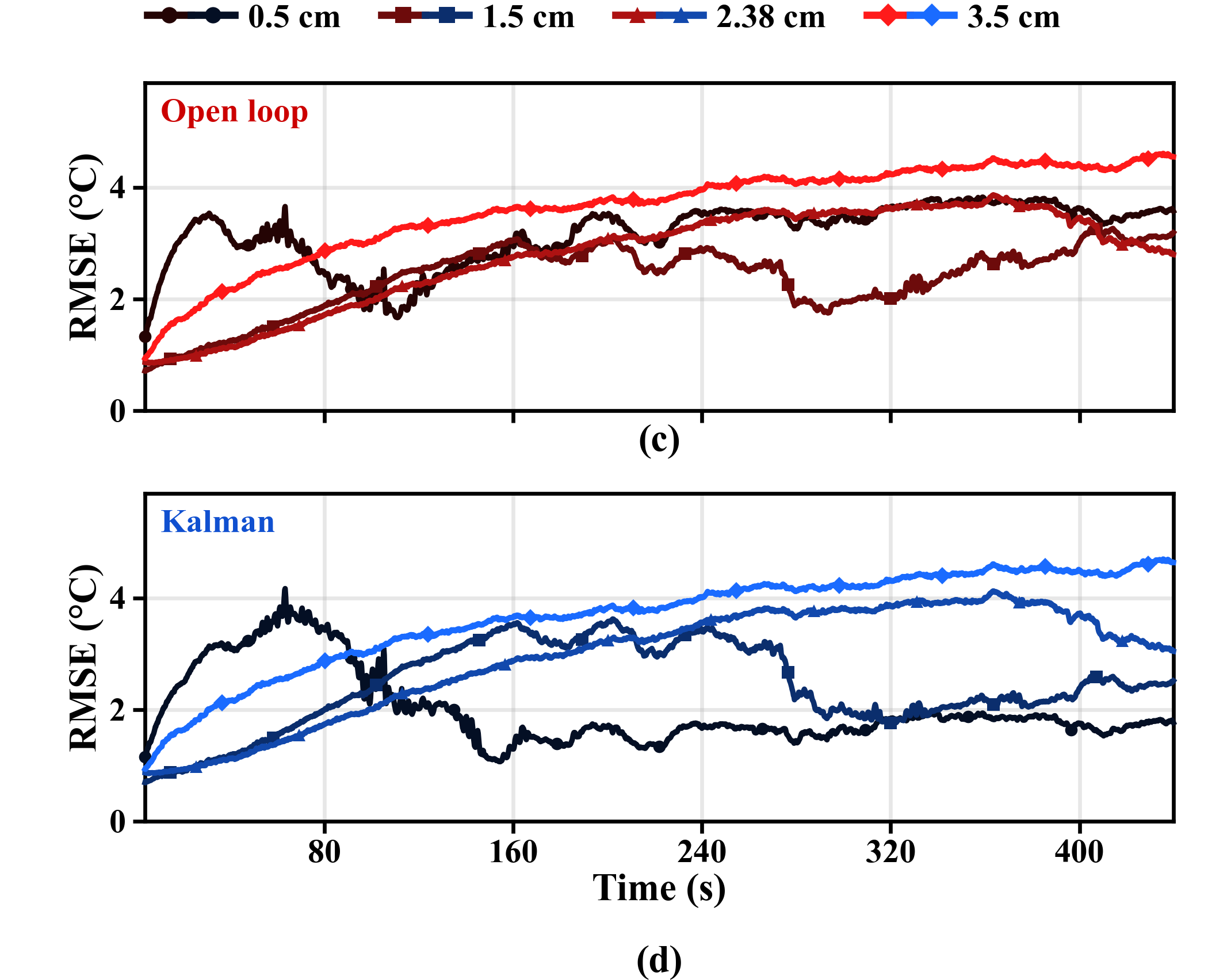}
    \vspace{-4mm} 
    \caption{\textbf{Kalman filter validation:} (a) Mean \acrshort{rmse} of filtered and open-loop estimates at withheld surface nodes versus distance to the nearest observed node; the shaded region marks the phantom depth span. (b) Per-node \acrshort{rmse} of the filtered estimate on the phantom surface, where only nodes with $x \leq \qty{-1}{\cm}$ were observed (marked $\times$). (c, d) \acrshort{rmse} over time at selected distances from the observed nodes for (c) open-loop prediction and (d) the filtered estimate; darker lines are closer to the observed nodes.}
    \label{fig:kalman_result}
\end{figure}

The subsurface cannot be observed directly, so we validated the Kalman filter by spatial extrapolation: only surface nodes with $x \leq \qty{-1}{\cm}$ were kept in the measurement update; the rest were removed from $\mathbf{H}$ and $\mathbf{V}$, and their estimates were compared against the camera. Under isotropic conduction, the distance from a withheld node to the nearest observed node serves as a proxy for depth below an observed point. The \acrfull{rmse} of the filtered and open-loop estimates was computed per node over the run (after a \qty{4}{\second} initialization period), then binned by distance~(\Cref{fig:kalman_result}). Filtering reduced \acrshort{rmse} by $57.0\%$ at the nodes nearest the observed strip and by $34.9\%$ at \qty{5}{\mm}, the depth of the target region, reaching approximate parity with open-loop prediction at \qty{15}{\mm}, the full sample depth.

\subsection{Closed-Loop Dose Delivery}
\label{sec:exp_valid_mpc}

\begin{figure*}[!t]
    \centering
    \newcommand{\resultpanel}[2]{%
        \begin{tikzpicture}
            \node[inner sep=0pt] (panel) {\includegraphics[width=0.5\linewidth]{#2}};
            \node[anchor=north west, xshift=3pt, yshift=-3pt,
                fill=white, inner sep=2pt,
                font=\small\bfseries] at (panel.north west) {(#1)};
        \end{tikzpicture}%
    }
    \subfloat{\resultpanel{a}{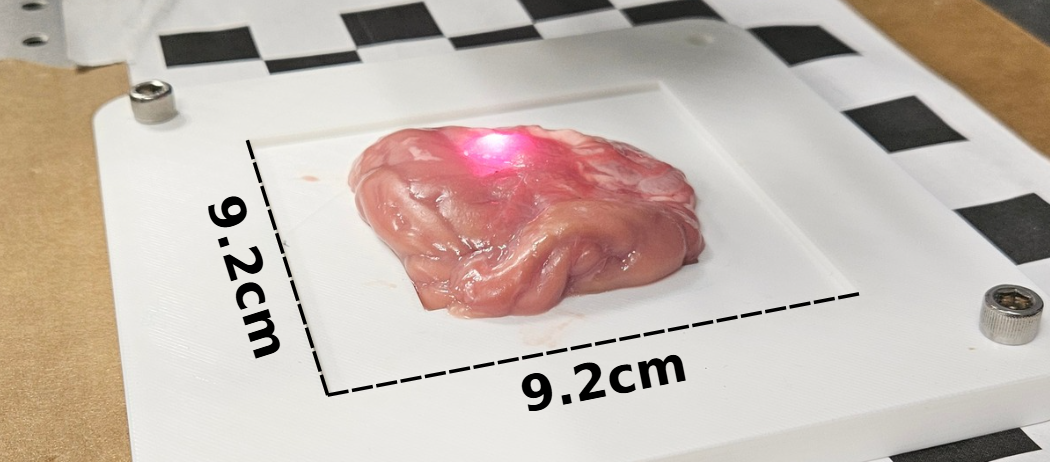}%
        \label{fig:exp_setup}}
    \hfil
    \subfloat{\resultpanel{b}{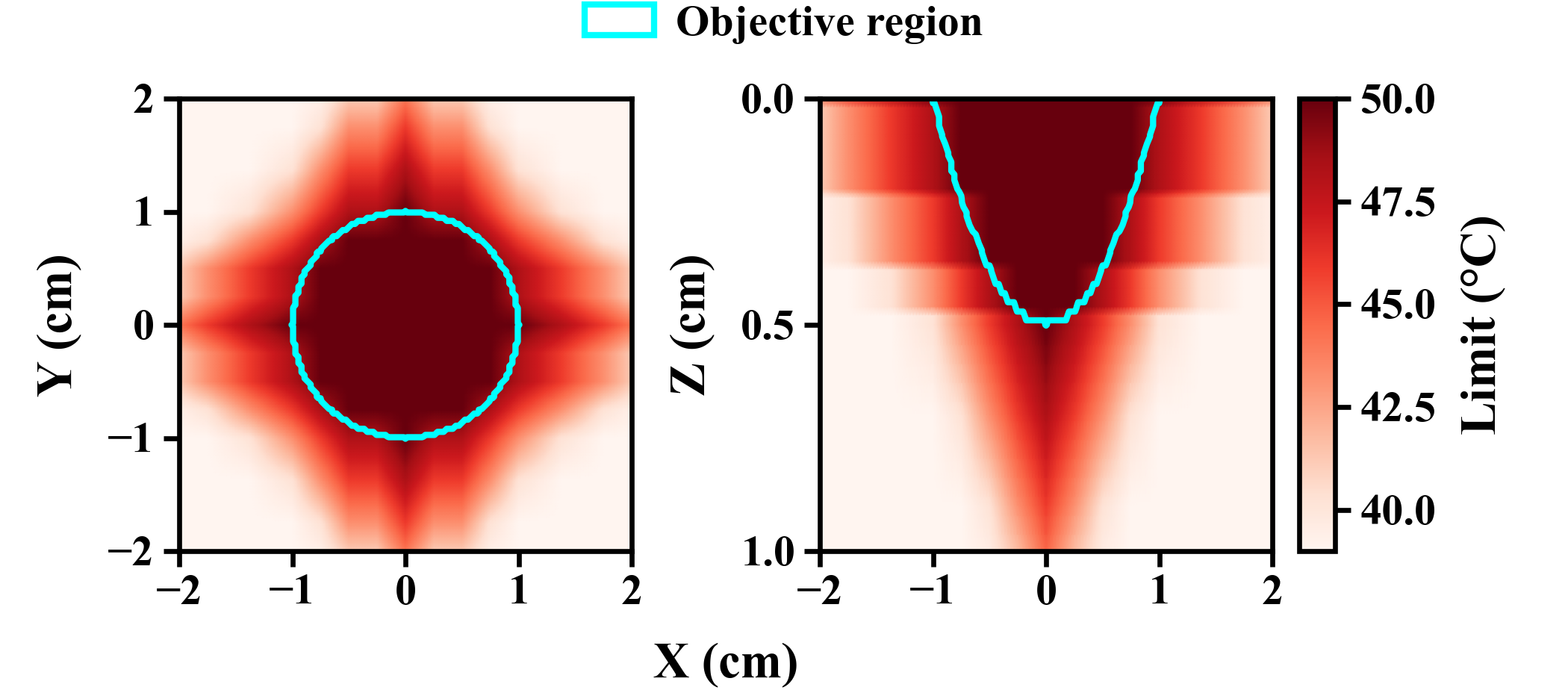}%
        \label{fig:exp_constraint}}

    \vspace{-1mm}
    \subfloat{\resultpanel{c}{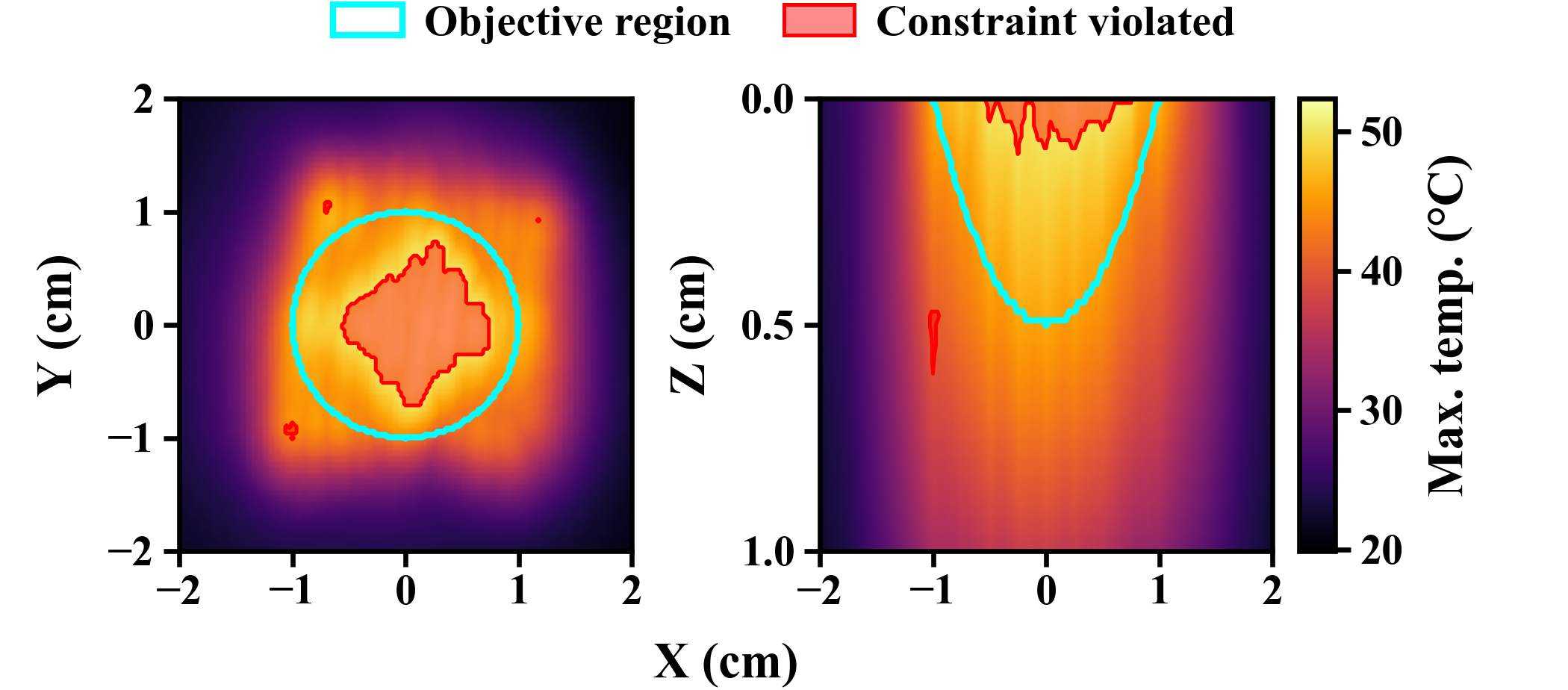}%
        \label{fig:exp_maxtemp}}
    \hfil
    \subfloat{\resultpanel{d}{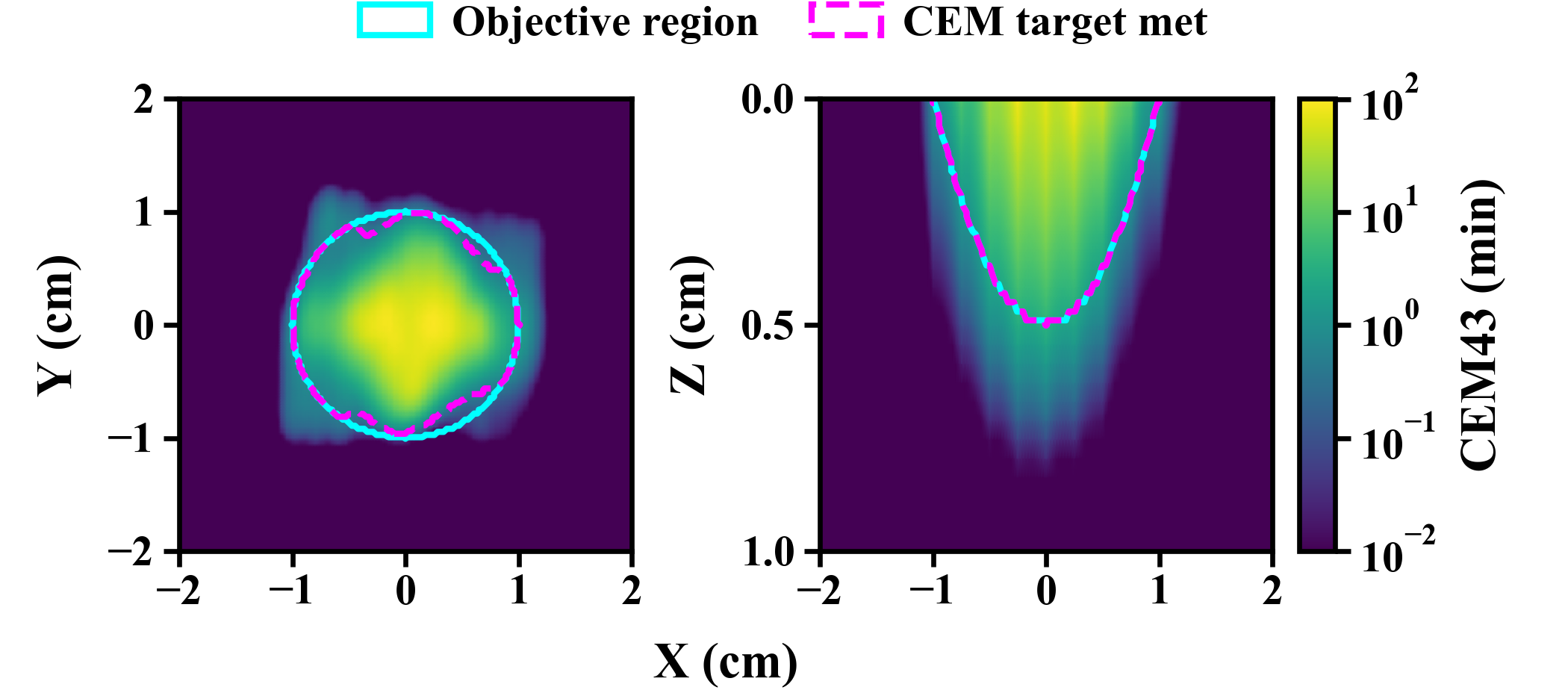}%
        \label{fig:exp_cem}}

    \caption{\textbf{Experimental setup and results:} (a)~Porcine brain during laser scanning. (b)~Spatially varying temperature limit shown for a paraboloid target, tapering from the \qty{50}{\celsius} limit inside the target region to \qty{39}{\celsius} outside. (c)~Maximum temperature reached, with regions exceeding the constraint shaded red. (d)~Accumulated CEM43 (logarithmic color scale), with regions meeting the \qty{0.5}{\minute} target dose outlined in dashed magenta. In (b)--(d), left panels show the top surface (as measured by the thermal camera for (c) and (d)) and right panels show the $y=0$ cross-section, down to \qty{1}{\cm} depth, for a representative paraboloid run.}
    \label{fig:exp_result}
\end{figure*}
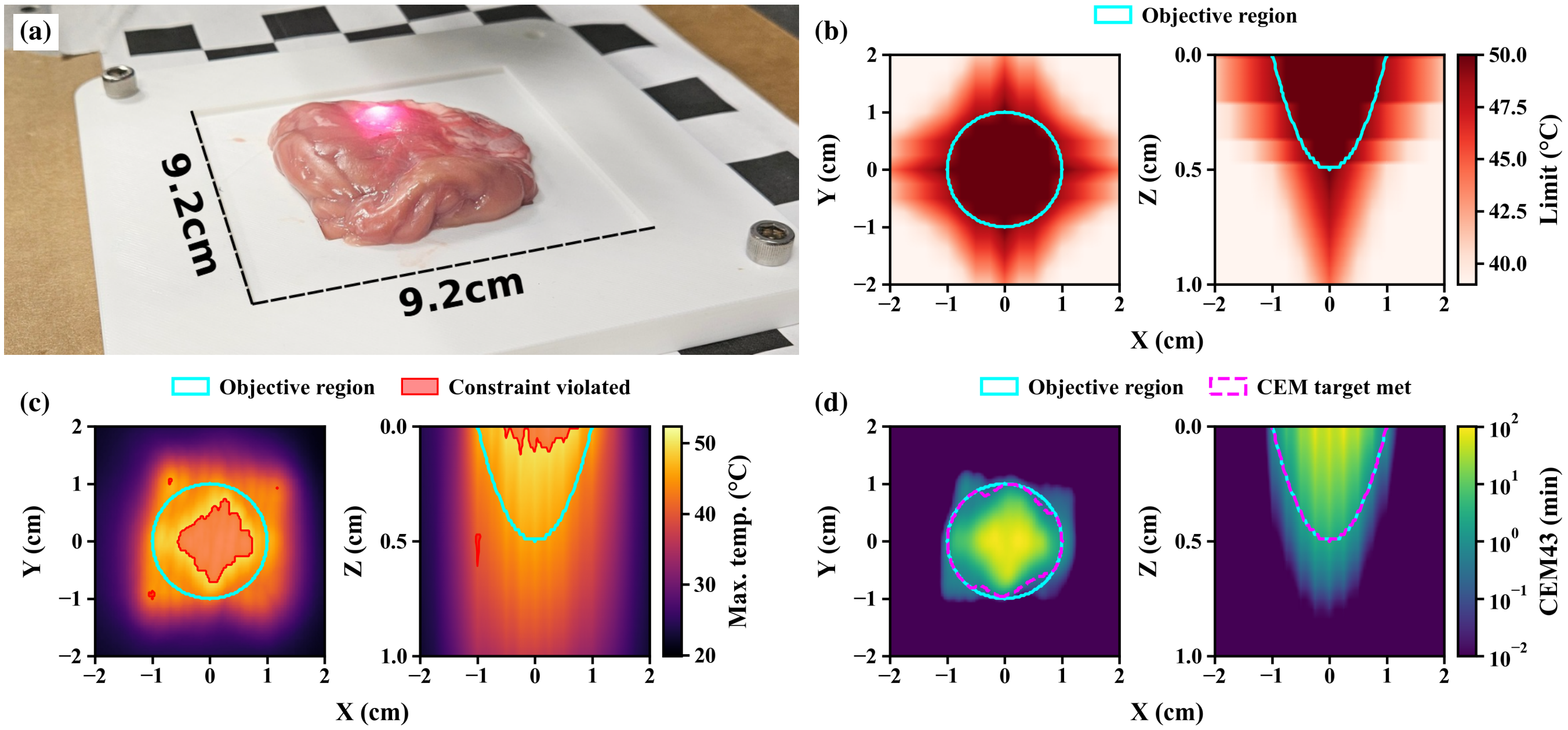

We ran all three targets in simulation and on \textit{ex vivo} porcine brain (\Cref{fig:exp_setup}) with the mean fitted brain parameters and the conditions in \Cref{sec:exp_setup}.
\begin{figure}[t]
    \centering
    \includegraphics[width=0.60\linewidth]{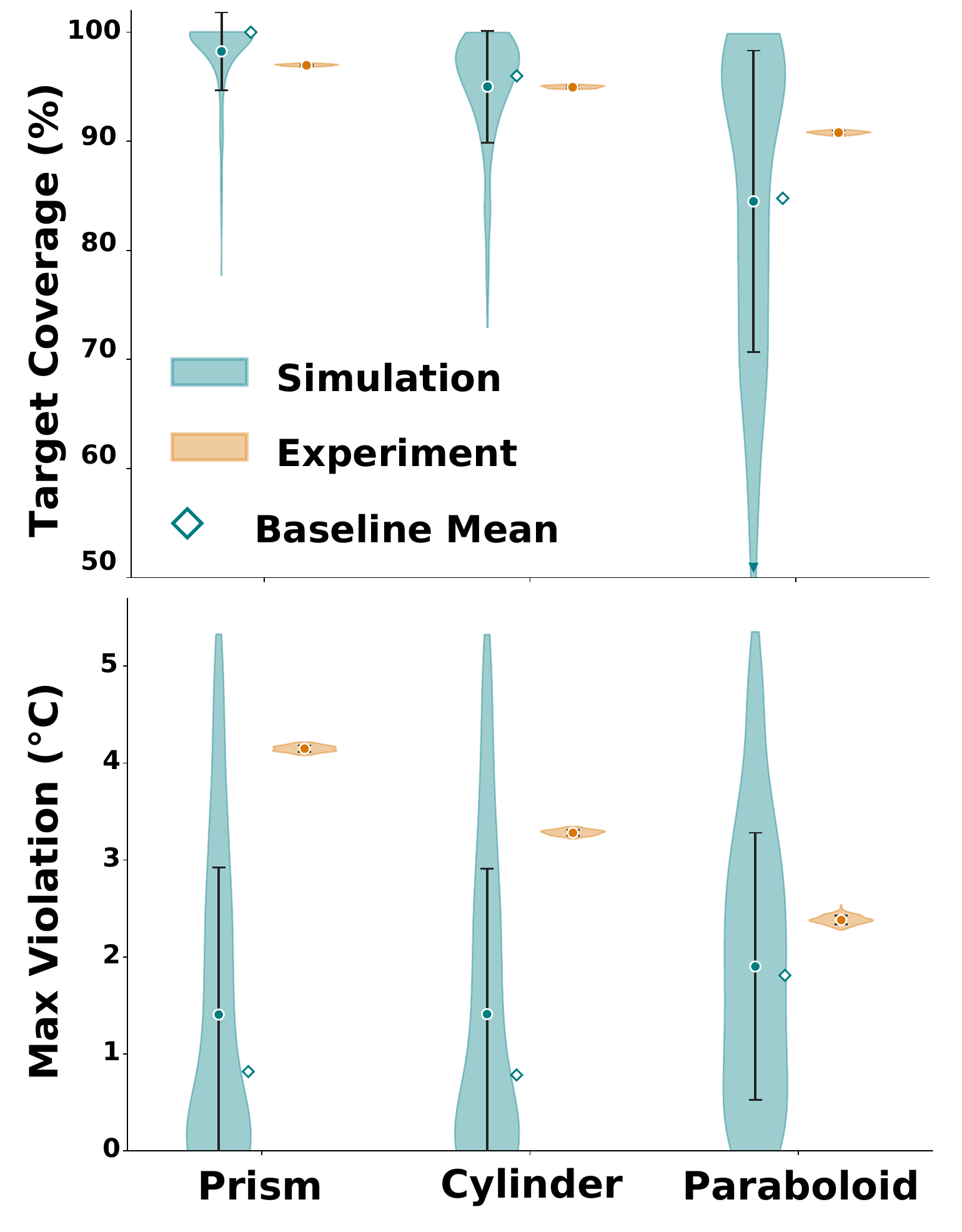}
\caption{\textbf{Tissue-parameter uncertainty:} Maximum temperature violation (bottom) and target coverage (top) in experiment and in open-loop simulations replaying the recorded power commands for 200 sampled parameter sets (\Cref{sec:exp_valid_mpc}). Violins exclude $\pm 2$ SD outliers; circles and bars show mean $\pm$ SD; diamonds show the mean-parameter simulations.}
    \label{fig:exp_param_uncertainty}
\end{figure}
\Cref{tab:exp_validation_metrics} reports target coverage (the fraction of the target reaching the target dose), CEM43 T90 (the dose met by 90\% of the target)~\cite{thrall2000using}, the violated volume as a percentage of the target volume, and the maximum and average violation over the violated region~(\Cref{fig:exp_result}). Subsurface contributions to the experimental metrics come from the filtered estimate, as subsurface temperatures were not measured. All trials achieved over $80\%$ target coverage. The largest violation, \qty{4.15}{\celsius} (prism), occurred at the surface in the taper band (local limit \qty{46.85}{\celsius}, peak \qty{51.0}{\celsius}), well below the \qty{60}{\celsius} necrosis threshold. Violations were extensive but small: limits were exceeded over \qtyrange{6.4}{25.0}{\percent} (simulation) and \qtyrange{11.3}{22.6}{\percent} (experiment) of the target volume, by a mean of at most \qty{0.35}{\celsius} and \qty{0.74}{\celsius}.

\begin{table}[!t]
\caption{Experimental Validation Performance Metrics\\
\normalfont Porcine brain. Each cell lists simulation\,/\,experiment.
}
\label{tab:exp_validation_metrics}
\centering
\setlength{\tabcolsep}{3pt}
\begin{tabular}{@{}lccc@{}}
\toprule
 & \textbf{Rect. Prism} & \textbf{Cylinder} & \textbf{Paraboloid}\\
\midrule
\textbf{Target Coverage (\%)} & 100.00\,/\,97.54 & 98.24\,/\,95.41 & 80.34\,/\,90.52\\
\textbf{CEM43 T90 (min)} & 5.23\,/\,1.95 & 2.00\,/\,1.13 & 0.15\,/\,0.56\\
\textbf{Constraint Violation (\%)} & 8.51\,/\,22.56 & 6.37\,/\,11.28 & 25.02\,/\,19.89\\
\textbf{Max Violation (\unit{\celsius})} & 0.57\,/\,4.15 & 0.57\,/\,3.26 & 1.77\,/\,2.38\\
\textbf{Avg. Violation (\unit{\celsius})} & 0.15\,/\,0.74 & 0.15\,/\,0.47 & 0.35\,/\,0.38\\
\bottomrule
\end{tabular}
\end{table}
To assess parameter uncertainty, we drew 200 parameter sets from a multivariate normal distribution with the fitted brain values and Jacobian-derived covariance (rejecting samples outside the fitting bounds; $h$ and $c_v$ fixed), replayed the recorded power commands for each shape, and computed coverage and peak violation (\Cref{fig:exp_param_uncertainty}). Simulated coverage and peak violation varied widely, most for the paraboloid, and the experimental values fell within this range for every shape, with the peak violations for the prism and cylinder in its upper tail.

\subsection{Simulated Raster Pattern Sweep} \label{sec:sim_raster_pattern}

While the controller sets laser power online, the raster speed and spacing are fixed before treatment. To guide their choice, we simulated five rasters per target, varying speed (\qtylist{0.5;1;2}{\mm\per\s}) and spacing (\qtylist{0.5;1;2}{\mm}) one at a time (\Cref{tab:sim_metrics}). Doubling the speed reduced coverage to $0.60$--$0.89\times$ baseline and doubling the spacing to $0.82$--$0.93\times$, whereas halving either improved it only to $1.00$--$1.02\times$ for the near-saturated prism and cylinder and $1.04$--$1.06\times$ for the paraboloid. Violations stayed small (mean exceedance at most \qty{0.38}{\celsius}), but their extent grew as the raster became slower or finer for the prism (\qtylist{2.8;8.5;10.5}{\percent} of the target volume at \qtylist{2;1;0.5}{\mm\per\s}) and cylinder, with no consistent trend for the paraboloid (\qtyrange{15.7}{25.0}{\percent}).

Speed and spacing act mainly through the scan time: halving either gave nearly the same coverage for every target (e.g., $99.77\%$ vs.\ $99.55\%$ for the cylinder, $83.50\%$ vs.\ $85.31\%$ for the paraboloid). Physically, adjacent lines pass about \qty{20}{\s} apart at \qty{1}{\mm\per\s}, long enough for heat to diffuse $\sqrt{\alpha t}\approx\qty{2.5}{\mm}$ (with thermal diffusivity $\alpha=k/c_v$), wider than any spacing tested, so the temperature field cannot resolve individual lines. At half the scan time, doubling the speed cost more coverage than doubling the spacing for the prism and cylinder ($83.53\%$ vs.\ $92.94\%$, $59.36\%$ vs.\ $80.81\%$), consistent with the power bound: at \qty{2}{\mm\per\s}, the beam dwells half as long at each spot, so holding the setpoint would require power above $P_\mathrm{max}$. Users can thus pick the shortest scan meeting the required coverage.

\begin{table}[!t]
\caption{Simulation Sweep Performance Metrics\\
\normalfont Porcine Brain Tissue. Columns list Speed/Spacing, with speed in mm/s and spacing in mm; $^\ast$ marks the baseline. Metrics are defined in \Cref{sec:exp_valid_mpc}. Bold: highest Target Coverage for each shape; underline: lowest.}
\label{tab:sim_metrics}
\centering
\setlength{\tabcolsep}{3pt}
\begin{tabular}{@{}lccccc@{}}
\toprule
\textbf{Speed/Spacing} & \textbf{1/1}$^\ast$ & \textbf{0.5/1} & \textbf{2/1} & \textbf{1/0.5} & \textbf{1/2}\\
\midrule\multicolumn{6}{l}{\textbf{Rect. Prism}}\\
\textbf{Target Coverage (\%)} & \textbf{100.00} & \textbf{100.00} & \underline{83.53} & \textbf{100.00} & 92.94\\
\textbf{CEM43 T90 (min)} & 5.23 & 8.53 & 0.14 & 10.79 & 0.71\\
\textbf{Constraint Violation (\%)} & 8.51 & 10.54 & 2.80 & 14.33 & 4.25\\
\textbf{Max Violation (\unit{\celsius})} & 0.57 & 0.67 & 0.55 & 0.62 & 0.74\\
\textbf{Avg. Violation (\unit{\celsius})} & 0.15 & 0.13 & 0.16 & 0.13 & 0.19\\
\midrule\multicolumn{6}{l}{\textbf{Cylinder}}\\
\textbf{Target Coverage (\%)} & 98.24 & \textbf{99.77} & \underline{59.36} & 99.55 & 80.81\\
\textbf{CEM43 T90 (min)} & 2.00 & 4.50 & 0.01 & 4.59 & 0.15\\
\textbf{Constraint Violation (\%)} & 6.37 & 7.75 & 1.28 & 9.99 & 3.17\\
\textbf{Max Violation (\unit{\celsius})} & 0.57 & 0.68 & 0.50 & 0.60 & 0.74\\
\textbf{Avg. Violation (\unit{\celsius})} & 0.15 & 0.13 & 0.15 & 0.13 & 0.19\\
\midrule\multicolumn{6}{l}{\textbf{Paraboloid}}\\
\textbf{Target Coverage (\%)} & 80.34 & 83.50 & 71.50 & \textbf{85.31} & \underline{70.04}\\
\textbf{CEM43 T90 (min)} & 0.15 & 0.23 & 0.05 & 0.27 & 0.08\\
\textbf{Constraint Violation (\%)} & 25.02 & 23.91 & 15.69 & 20.57 & 21.06\\
\textbf{Max Violation (\unit{\celsius})} & 1.77 & 1.89 & 1.94 & 1.65 & 2.30\\
\textbf{Avg. Violation (\unit{\celsius})} & 0.35 & 0.32 & 0.32 & 0.30 & 0.38\\
\bottomrule
\end{tabular}
\end{table}

\subsection{Effect of Setpoint and Temperature Limit on Dose Delivery}\label{sec:temp_limit}

\begin{figure}[t]
  \centering
  \vspace{-2mm}
  \newcommand{\labeledtempimage}[4][]{%
    \begin{tikzpicture}
      \node[inner sep=0pt] (img)
        {\includegraphics[width=#3]{#4}};
      \node[
        anchor=north west,
        xshift=3pt,
        yshift=-3pt,
        fill=white,
        inner sep=2pt,
        font=\small\bfseries,
        #1
      ] at (img.north west) {(#2)};
    \end{tikzpicture}%
  }
  \subfloat{%
    \labeledtempimage[anchor=south west, xshift=0pt, yshift=0pt]{a}{0.45\linewidth}
      {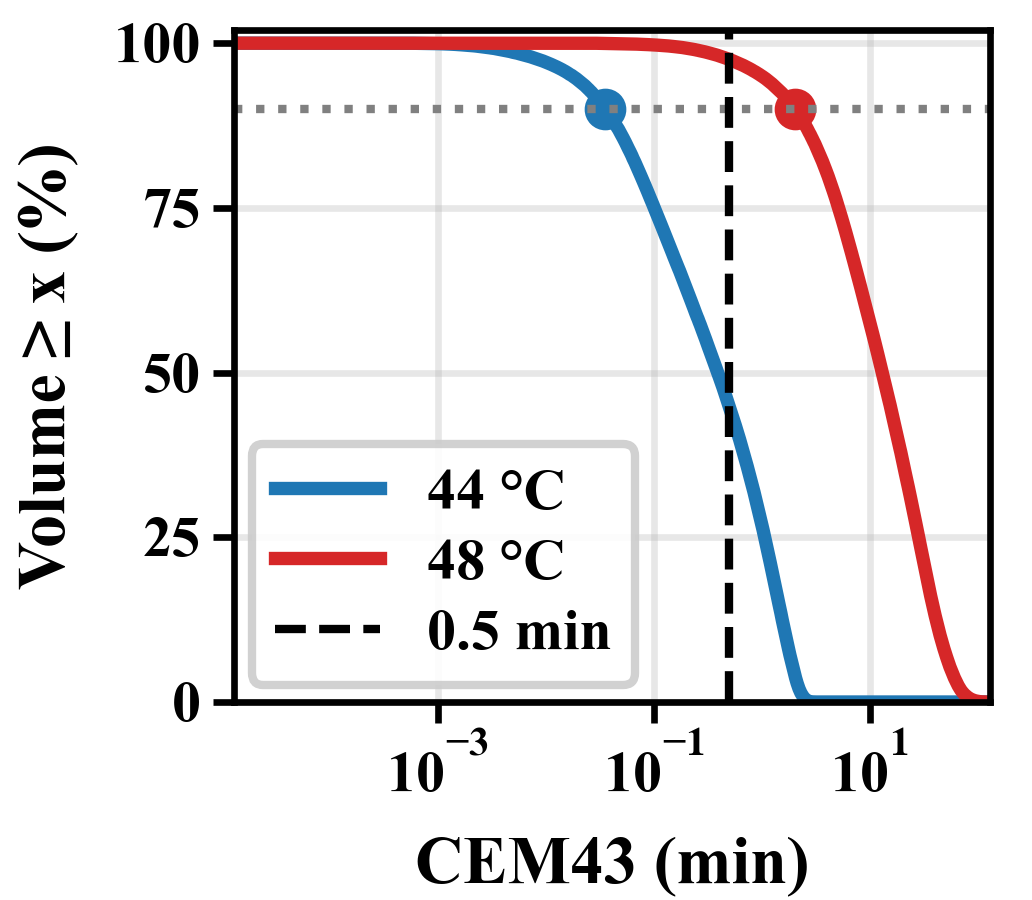}%
    \label{fig:temp_dose_volume}}
  \hfil
  \subfloat{%
    \labeledtempimage[anchor=south west, xshift=0pt, yshift=0pt]{b}{0.45\linewidth}
      {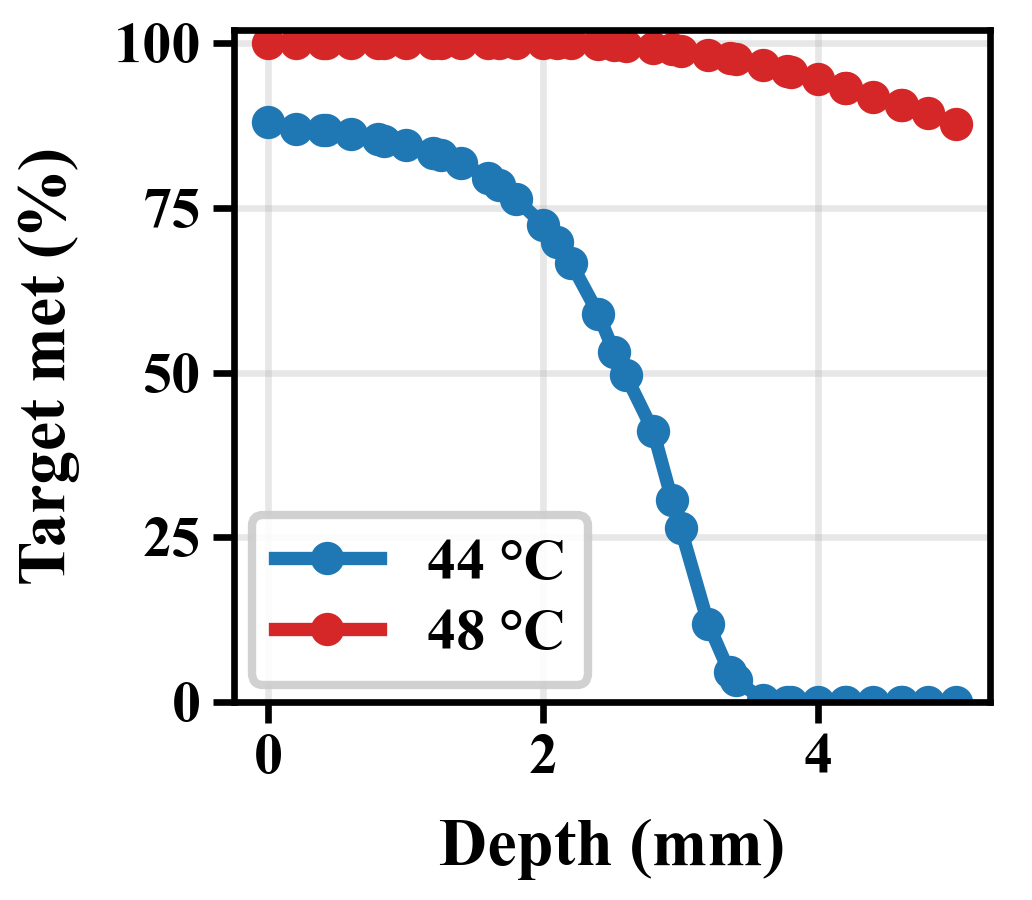}%
    \label{fig:temp_met_depth}}
  \vspace{-2mm}
  \subfloat{%
    \labeledtempimage{c}{\linewidth}
      {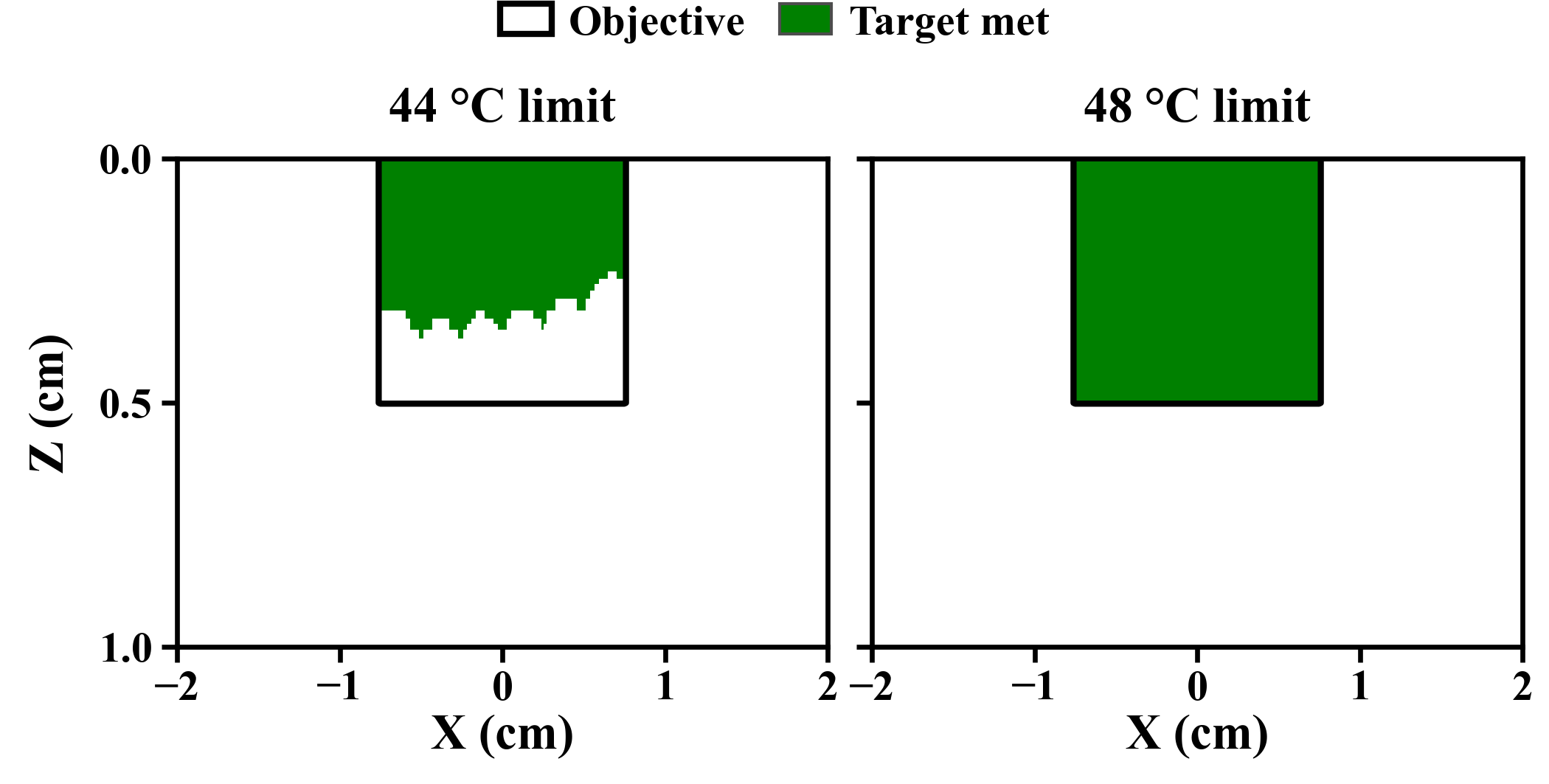}%
    \label{fig:temp_cem_met}}
  \vspace{-3mm}
  \caption{\textbf{Porcine experiment at \qty{44}{\celsius} and \qty{48}{\celsius}:} (a) Dose-volume curves, with T90 markers and the \qty{0.5}{\minute} target dose line. (b) Target coverage versus depth. (c) Cross-section ($y=0$) of the target region (black outline) showing where the target dose is met (green) at \qty{44}{\celsius} (left) and \qty{48}{\celsius} (right).}
  \vspace{-4mm}
  \label{fig:temp_limit}
\end{figure}
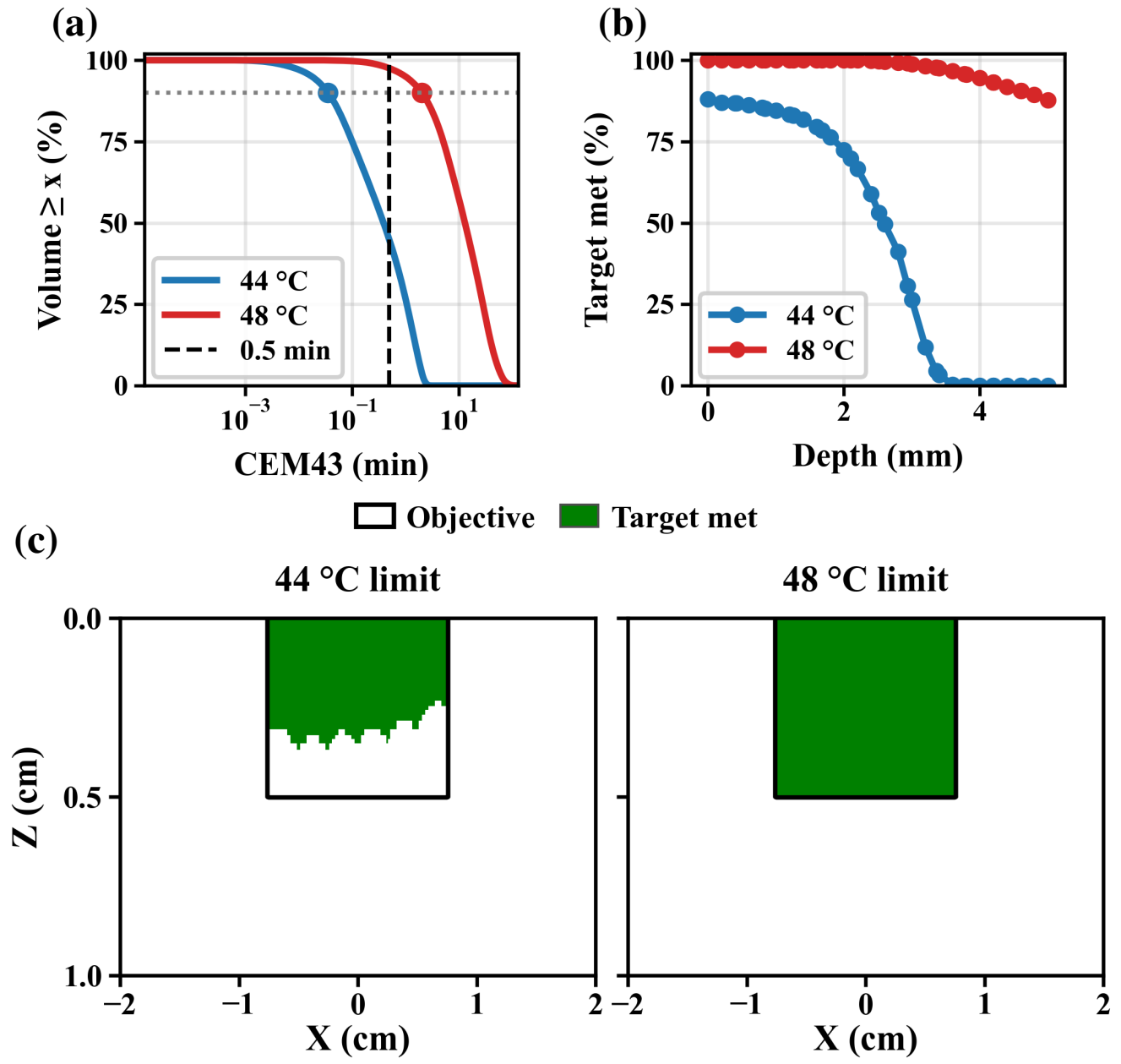

We then repeated the rectangular-prism experiment on porcine brain with the temperature setpoint and the limit within the target region both lowered to \qty{44}{\celsius}, keeping the target dose, raster (\qty{1}{\mm\per\s}, \qty{1}{\mm}), and model parameters unchanged. \Cref{fig:temp_limit} compares these settings with the baseline (\qty{48}{\celsius} setpoint, \qty{50}{\celsius} limit). At \qty{44}{\celsius}, target coverage was \qty{44.87}{\percent} (T90 \qty{0.04}{\minute}), versus \qty{97.54}{\percent} (\qty{1.95}{\minute}) at \qty{48}{\celsius} (\Cref{fig:temp_dose_volume}), with mean violations of \qty{0.39}{\celsius} and \qty{0.74}{\celsius}. The shortfall occurred below \qty{3.5}{\mm} depth (\Cref{fig:temp_met_depth,fig:temp_cem_met}), where the lower surface temperature could not drive enough heat to deep nodes within the scan time, as in \Cref{sec:sim_raster_pattern}. Raising the setpoint and limit thus improved depth coverage at little cost in constraint adherence, so the setpoint should be as high as the safety limit allows.

\section{Discussion and Conclusion}\label{sec:discussion}

We present \acrshort{trats}, a GPU-accelerated, physics-informed \acrshort{mpc} framework that combines a finite-element thermal model, thermal-camera feedback, and Kalman-filtered subsurface estimation to deliver a prescribed CEM43 dose to volumetric targets, reaching \qtyrange{90.5}{97.5}{\percent} coverage in \textit{ex vivo} porcine brain with a mean limit violation below \qty{1}{\celsius} in every trial.

In the fitted brain model, $\mu_\mathrm{e}$ attenuates the source by only about 21\% over the \qty{5}{\mm} target depth, so the boundaries set the depth gradient: the nearly adiabatic top surface stays hottest and the limit binds there, while the base \qty{15}{\mm} below is held at \qty{21}{\celsius}. With the exponential dose rate, this explains the surface-concentrated CEM43 (\Cref{fig:exp_cem}) and the depth shortfall at \qty{44}{\celsius}. Surface temperatures constrain attenuation with depth only weakly, however, and literature properties at \qty{1060}{\nm} imply an optical penetration depth of roughly \qtyrange{4}{7}{\mm} in brain~\cite{jacques2013optical}, so deposition is likely shallower than modeled. Our \qty{7}{\minute} treatments suit \acrshort{bbb} opening; sensitizing hyperthermia, which lasts up to an hour~\cite{behrouzkia2016hyperthermia}, could trade that time for lower setpoints that flatten the depth gradient, since a \qty{4}{\celsius} lower setpoint needs only $2^4=16\times$ the time. The filter's extrapolation error stayed within the \qty{2}{\celsius} setpoint margin over the \qty{5}{\mm} target depth; deeper targets would need a wider margin or subsurface thermometry.

Experiments had lower coverage than simulation for the prism and cylinder but higher for the paraboloid, with larger peak violations (\qtyrange{2.4}{4.2}{\celsius} vs.\ \qtyrange{0.6}{1.8}{\celsius}). The simulated violations reflect solver tolerance and the finite horizon: over \qty{1.6}{\second}, heat diffuses only $\sqrt{\alpha N\Delta t}\approx\qty{0.7}{\mm}$, whereas reaching $L=\qty{5}{\mm}$ takes $L^2/\alpha\approx\qty{80}{\s}$, so the controller cannot anticipate heat arriving in the taper band after the beam has passed. The additional \qtyrange{0.6}{3.6}{\celsius} in experiment points to model mismatch: subsurface temperatures are inferred, and parameters come from short single-point cycles assuming homogeneous, temperature-independent tissue. Sampled parameter uncertainty spans the experimental values (\Cref{fig:exp_param_uncertainty}), and the spatial clustering of violations (\Cref{fig:exp_maxtemp}) suggests local deviations in absorption and geometry.

Future work will lengthen the horizon at the same cost with move blocking or the reduced-order modal model used for fitting, track local deviations with online adaptation as in~\cite{wu2025hierarchical}, and tighten each node's limit by a multiple of its estimated standard deviation, $\sqrt{[\boldsymbol{\Sigma}]_{jj}}$, rather than a uniform margin. Subsurface thermometry and temperature-dependent, heterogeneous tissue models will close the simulation--experiment gap. We will also integrate 3D tumor maps to define constraints~\cite{ma2025tumormap,sperber2024blinded}, data-driven and \acrshort{oct}-surface-aware path planning~\cite{prakash2026octn,ma20233d}, and move toward \textit{in vivo} validation.
\vspace{-5mm}

\bibliographystyle{IEEEtran}  
\bibliography{IEEEfull}  

\end{document}